\documentclass[11pt]{article}

\usepackage[preprint]{acl}
\usepackage{times}
\usepackage{latexsym}
\usepackage[T1]{fontenc}
\usepackage[utf8]{inputenc}
\usepackage{microtype}
\IfFileExists{inconsolata.sty}{\usepackage{inconsolata}}{}
\usepackage{graphicx}
\usepackage{booktabs}
\usepackage{multirow}
\usepackage{amsmath}
\usepackage{amssymb}
\usepackage{xcolor}
\usepackage{xspace}
\usepackage{pifont}
\usepackage{tikz}
\usepackage[normalem]{ulem}
\usetikzlibrary{positioning,arrows.meta,fit,backgrounds,calc,shapes.misc}

\newcommand{\method}{SparseSpec\xspace}
\newcommand{\fld}[1]{\texttt{#1}}
\newcommand{\cmark}{\ding{51}}
\newcommand{\xmark}{\ding{55}}
\newcommand{\na}{N/A}
\title{Which Embodied Reasoning Fields Matter?\\An Intervention-Guided Compact Textual Interface for VLAs}

\author{
  Junyi Zhao\thanks{\ \ Equal contribution.} \quad
  Xingbo Hui\footnotemark[1] \quad
  Yihao Qin \quad
  Mingwen Zhang \quad
  Qi Cao \quad
  Changsheng Ma\thanks{\ \ Corresponding author.} \\
  Lanzhou University
}

\begin{document}
\maketitle

% ==============================================================================
% SparseSpec v12.2
% ==============================================================================
% Allow more flexibility when justifying prose in narrow columns.
% Keep the font's natural word space, stretch and line height.
\AddToHook{para/begin}[prose]{%
  \spaceskip=0pt
  \ifdim\hsize=\columnwidth
    \ifdim\fontdimen6\font>10pt
      \spaceskip=\fontdimen2\font plus \fontdimen3\font minus 0.135em\relax
      \looseness=-1\relax
    \fi
  \fi}
\begin{abstract}
Explicit reasoning lets a vision-language-action (VLA) model state its next move before acting, so a decision such as \emph{close gripper} can be edited. However, full traces are costly, and a field's value for action prediction may differ from its influence on edits. Across seven reasoning fields of a 1B VLA, object boxes and gripper coordinates take a large share of decoding passes, yet replacing them with earlier values barely changes gripper accuracy near state transitions. Jointly replacing the motion command and its rationale lowers this accuracy by 20.0 points, more than the 9.2-point sum of their separate effects. We introduce \mbox{\textbf{SparseSpec}}, which retains the subtask and an editable motion command, selectively generates a spatial premise, and uses parameter-free suffix speculative decoding. It solves 91.0\% of LIBERO-90 episodes; with matched inputs and decoding, a compact policy runs $3.12\times$ as fast as full reasoning at equivalent success (2-point margin). Sustained command edits increase direction reversals and, at grasp onset, gripper opening relative to sham edits. Under matched fine-tuning, these effects are stronger in compact traces, and removing full-trace rationales narrows this difference.
\end{abstract}

\section{Introduction}
\begin{figure}[t]
  \centering
  \includegraphics[width=\columnwidth]{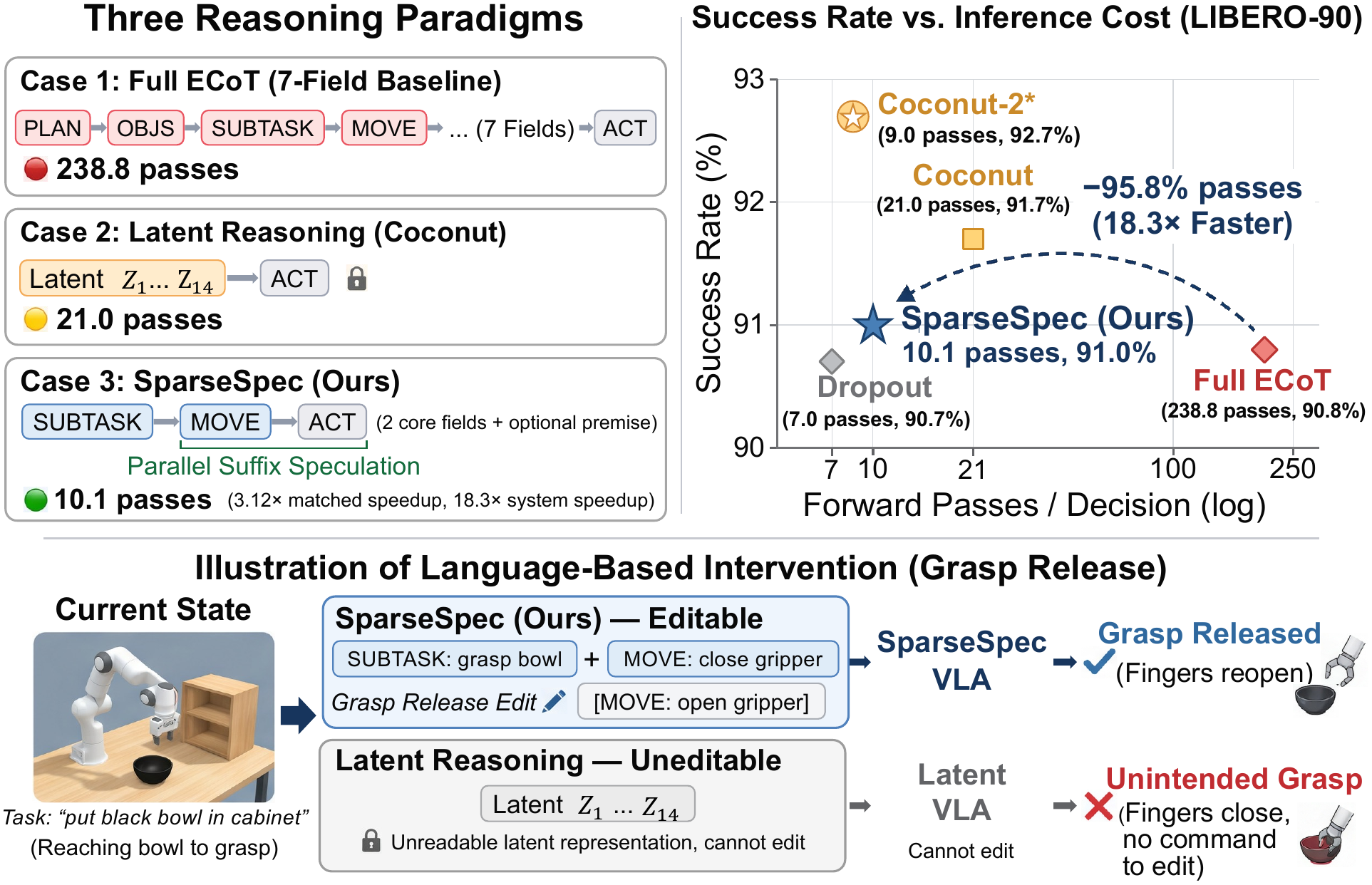}
  \caption{\textbf{Editable reasoning at a fraction of the cost.} SparseSpec keeps only the subtask and motion command of full ECoT (plus an optional premise). Editing the command (bottom) asks the robot to release the bowl; latent Coconut has no intermediate command to edit. 18.3$\times$ compares complete systems (matched: 3.12$\times$, \S\ref{sec:rq2}). $^{\ast}$No retraining.}
  \label{fig:teaser}
\end{figure}

A robot is instructed to put a black bowl in a cabinet. As it reaches for the bowl, suppose it starts to close its gripper too early. Can we make it reopen the gripper without changing the task instruction? With embodied chain-of-thought reasoning (ECoT), a vision-language-action (VLA) model states its next move before acting~\citep{zawalski2024ecot}. Because the action is decoded after this text, rewriting the move from \emph{close~gripper} to \mbox{\emph{open~gripper}} can change the decision itself (Figure~\ref{fig:teaser}, bottom). However, MiniVLA-ECoT generates about 250 tokens per decision, decoded one at a time. Reasoning dropout~\citep{chen2025ecotlite} and latent reasoning with Coconut~\mbox{\citep{hao2024coconut}} reach similar success on LIBERO-90 with far fewer forward passes, but leave no explicit motion command to edit (Figure~\ref{fig:teaser}, top).\looseness=-1

Recent work shortens embodied reasoning by asking which parts help predict actions, refining traces by their information about actions~\citep{ganai2026rnb}, reusing earlier reasoning~\citep{ssTrm} or skipping fields~\citep{ssAware}. These criteria target prediction rather than control, and the two can diverge. A field may add little information about the action yet decide how the policy responds to an edit. A motion command and its rationale, for instance, often state the same direction. Such redundancy can preserve the action when one field is perturbed, but weaken an edit to that field alone. We therefore ask: \textbf{Which reasoning fields should a VLA retain to preserve task success and let us steer specific actions through language at lower cost?}\looseness=1

We intervene on the seven ECoT fields of a 1B VLA, individually and jointly, near gripper state transitions. Object boxes and gripper coordinates account for about 42\% of the decoding passes of a full trace, yet making both stale costs only 0.8 points of gripper accuracy. The motion command and its rationale behave as this redundancy suggests: making both stale costs 20.0 points, more than the 9.2-point sum of their separate effects.

Should the rationale then be kept or dropped? Consider a rationale such as \emph{``the bowl is to the left, so moving left will align the gripper.''} The first clause describes a spatial relation, while the second repeats the motion in \textsc{move}. Editing \textsc{move} alone leaves the original recommendation intact, potentially introducing conflicting guidance. This observation suggests separating spatial context from motion recommendations.

Building on these findings, we introduce \textbf{SparseSpec}, a compact textual interface that retains the current subtask (\textsc{subtask}) and an editable motion command (\textsc{move}), and selectively generates a spatial premise from the rationale without the repeated motion recommendation. Because phrases recur across decisions, parameter-free suffix speculative decoding drafts them from earlier text and verifies them in parallel against the current observation~\citep{leviathan2023speculative,oliaro2025suffixdecoding}.

SparseSpec achieves 91.0\% task success on LIBERO-90. In a separate comparison with matched inputs and decoding, a compact policy without the gripper prompt runs $3.12\times$ as fast as full ECoT with equivalent success within a 2-point margin. Sustained edits to SparseSpec's \textsc{move} increase direction reversals and grasp releases relative to sham edits, and under matched fine-tuning these effects are stronger in compact traces than in full ones. Removing the rationale from full traces substantially narrows this difference, whereas rewriting it improves only direction reversal, suggesting that redundant motion descriptions can weaken targeted edits (Section~\ref{sec:rq3}).

We make three contributions.
\textbf{(1)} Through individual and joint field interventions, we reveal a mismatch between decoding cost and influence on actions, and a non-additive interaction between the motion command and its rationale.
\textbf{(2)} We introduce SparseSpec, a compact textual interface that keeps an editable motion command and separates the spatial context of its rationale from the repeated motion recommendation; with parameter-free suffix speculative decoding, it reduces inference cost at equivalent task success.
\textbf{(3)} Through sham-controlled closed-loop edits under matched fine-tuning, we show that command edits take effect more often in compact traces and that removing the rationale left in a full trace closes much of this difference.

\section{Related Work}
\subsection{Structure and Selection of Reasoning}

ECoT~\citep{zawalski2024ecot} links planning, grounding and motion in text, and EMMA-X~\citep{ssEmma} adds look-ahead spatial reasoning. Later work asks which parts to generate and when. R\&B-EnCoRe~\citep{ganai2026rnb} bootstraps action-predictive reasoning through self-supervision. AWARE~\citep{ssAware} selects, for each state, the reasoning primitives that minimize action error under a full-reasoning teacher, and corrupts direction words or coordinates to test reliance on them. TRM-VLA~\citep{ssTrm} reuses reasoning across keyframes with memory, and \mbox{OneTwoVLA}~\citep{lin2026onetwovla} decides when to reason at all. We examine individual and joint field effects and investigate how redundant motion descriptions influence command editability.

\subsection{Efficient Reasoning and Decoding for VLAs}

Reasoning dropout lets VLAs act without generating explicit traces~\citep{chen2025ecotlite,sun2026ervla}, and latent reasoning replaces text with continuous states~\citep{hao2024coconut,bai2026lara,ssMirth}. Both reduce decoding overhead but leave no explicit motion command to edit in these inference modes. Fast ECoT~\citep{duan2025fastecot} reuses high-level reasoning and runs reasoning modules asynchronously, and Spec-VLA~\citep{wang2025specvla} speculatively decodes action tokens with relaxed acceptance. Building on speculative and suffix decoding~\citep{leviathan2023speculative,oliaro2025suffixdecoding}, SparseSpec drafts recurring text from earlier decisions, verifies it against the current observation, and retains an editable motion command.

\subsection{Faithfulness and Language-Based Control}

A trace may omit influences on a prediction~\citep{turpin2023unfaithful}, and perturbations test whether a prediction depends on it~\citep{lanham2023measuring}; in driving, \citet{foutter2026faithfulness} distinguish functional utility from faithfulness. Language can also steer behaviour. RT-H~\citep{belkhale2024rth} exposes language motions for human correction, YAY Robot and Hi Robot~\citep{shi2024yay,shi2025hirobot} fold user feedback into high-level policies, and thinking intervention~\citep{wu2025thinking} inserts guidance into a language model's reasoning.

Closest to our work, Altered Thoughts~\citep{trinh2026altered} shows that editing or replacing a VLA's reasoning can disrupt or partly restore task success. TRUST~\citep{karnik2026trust} separates the correctability of reasoning from its actionability and finds that inverting claims in its manipulation policy's reasoning (e.g., \emph{grasp} to \emph{release}) does not reliably move the action in the intended direction. We ask how trace structure shapes command editability: with the task instruction fixed, we compare compact and full traces under matched fine-tuning and sham-controlled edits, and test whether a rationale left in place weakens the edited command. These tests establish neither faithful explanations nor autonomous error detection.

\section{Method}
\label{sec:method}
\begin{figure*}[t]
  \centering
  \includegraphics[width=\textwidth]{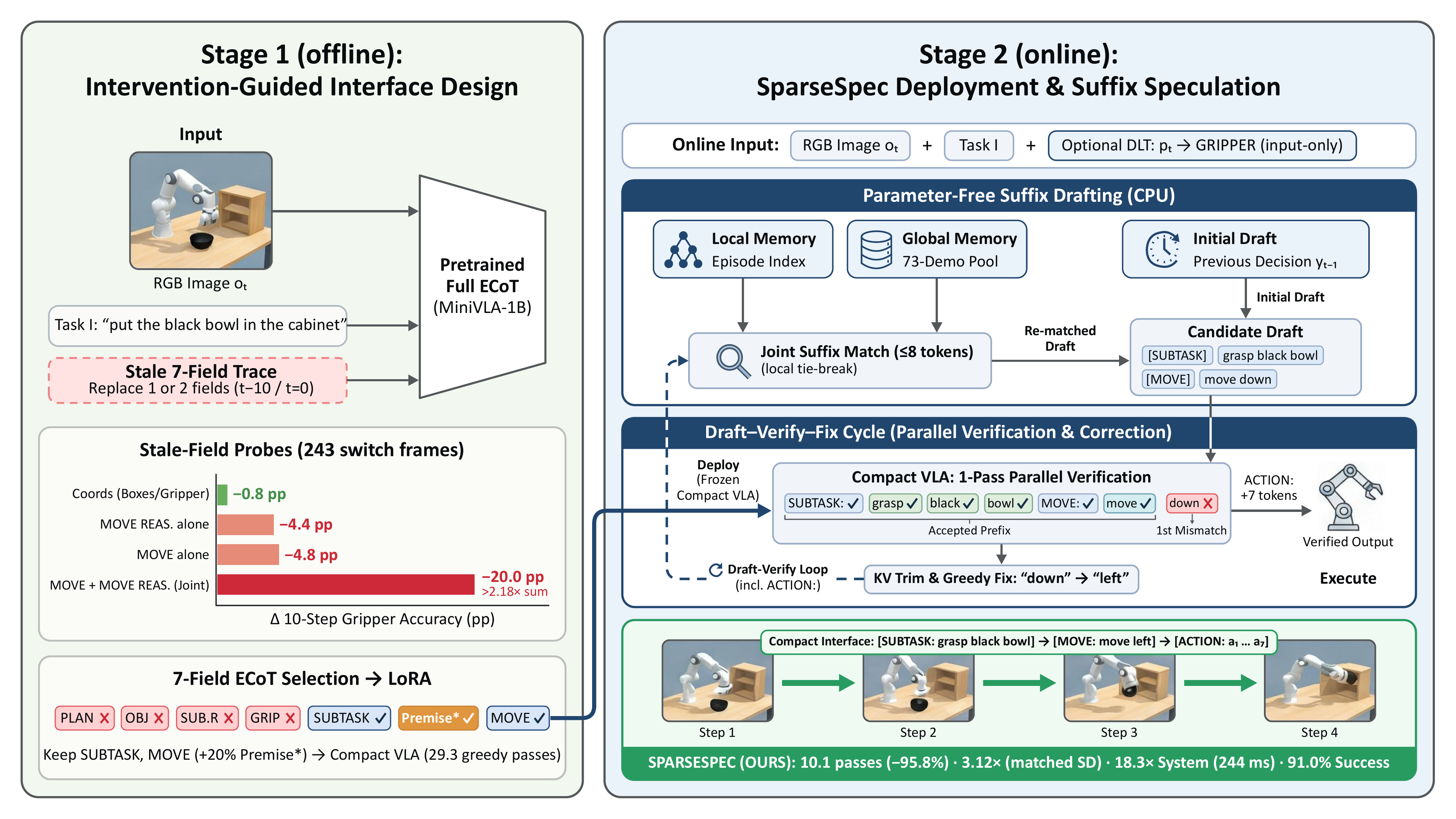}
  \caption{Overview of \method. \emph{Stage 1 (offline):} we make fields of the full ECoT trace stale and measure gripper accuracy near switches, then keep \fld{SUBTASK}, \fld{MOVE} and an optional premise (the first spatial clause of \fld{MOVE REASONING}). \emph{Stage 2 (online):} the CPU drafts text from earlier decisions and a demonstration pool; the policy verifies the draft in one parallel pass, here accepting \emph{move} and correcting \emph{down} to \emph{left}, and its output equals greedy decoding in exact arithmetic.}
  \label{fig:method}
\end{figure*}

Our method has two stages (Figure~\ref{fig:method}). Stage~1 probes how individual reasoning fields and their interactions affect action prediction. Stage~2 uses these observations to build a compact trace with an editable motion command and accelerates its generation with suffix speculative decoding.

% Main method figure (Figure 2). Vector export of the supplied MiniVLA flowchart.

\subsection{Preliminaries}
An embodied chain-of-thought policy $\pi_\theta$ acts in decisions. At decision $t$ it receives an image $o_t$ and a task instruction $l$, writes a trace of $K$ text fields and then decodes action tokens:
\begin{align}
r_t&=(f^1_t,\dots,f^K_t)\sim\pi_\theta(\cdot\mid o_t,l),\label{eq:policy}\\
a_t&\sim\pi_\theta(\cdot\mid o_t,l,r_t).\nonumber
\end{align}
In MiniVLA-ECoT~\citep{belkhale2024minivla,zawalski2024ecot}, $K{=}7$ and $a_t$ encodes the next ten control steps. \textsc{Plan}, \textsc{Subtask Reasoning} and \textsc{Subtask} set the task context. \textsc{Move} states the next motion (\emph{move left}), and \textsc{Move Reasoning} justifies it (\emph{``the bowl is to the left, so moving left will align it''}). \textsc{Gripper Position} and \textsc{Visible Objects} give gripper pixels and object boxes.

\paragraph{Field interventions.}
To ask whether the action reads field $k$, we replace it while keeping the image, the instruction and all other fields, and decode the action again:
\begin{equation}
a_t^{(k)}\sim\pi_\theta\big(\cdot\mid o_t,l,\,r_t\,[\,f^k_t\leftarrow\tilde f^{\,k}\,]\big).
\label{eq:intervene}
\end{equation}
A \emph{stale} substitute $\tilde f^{\,k}$ is the value written at the previous decision, ten control steps earlier. Replacing several fields at once tests whether they are read jointly.

\paragraph{Edits.}
To steer the robot, we replace \textsc{Move} with a new command $\tilde m$ for $H$ consecutive decisions, for example \emph{close gripper}~$\to$~\emph{open gripper} in the bowl example. Rewinding the decoder and feeding text can itself change behaviour, so every edit is paired with a \emph{sham} that feeds the original command through the same procedure. We report the edit's effect as the difference between the two.

\subsection{Stage 1: Probing the Trace}
\label{sec:rq1}
\begin{figure*}[t]
  \centering
  \includegraphics[width=\textwidth]{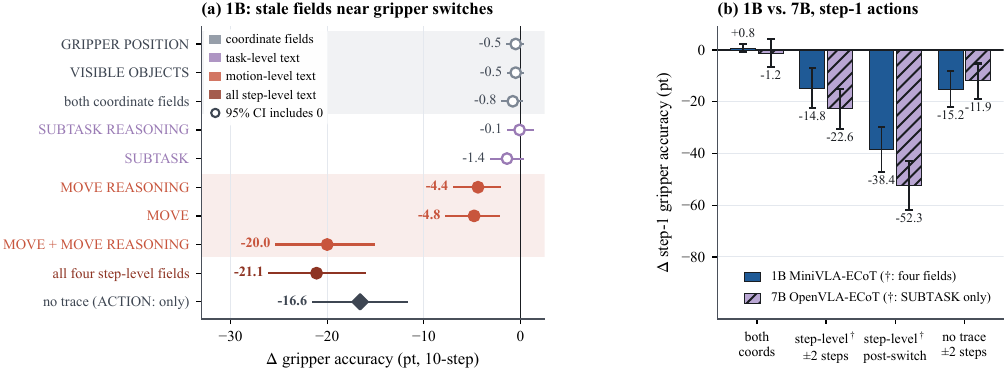}
\caption{Field substitutions near gripper switches. (a) Change in ten-step gripper accuracy on 243 frames (95\% trajectory intervals; filled markers exclude zero). The two motion fields together cost 20.0 points, against 9.2 predicted by addition. (b) Step-1 accuracy. $\dagger$The step-level intervention affects four fields at 1B but only \fld{SUBTASK} at 7B, the only populated step-level field.}
  \label{fig:causal}
\end{figure*}

We sample 1,400 frames from 185 demonstrations held out from adaptation (Appendix~\ref{app:data}). Reasoning matters mostly near gripper switches: supplying the trace raises ten-step gripper accuracy from 96.2\% to 96.8\% in free motion, but from 73.9\% to 90.5\% on the 243 frames within two steps of an open/close switch. We therefore intervene on these frames (Figure~\ref{fig:causal}).

\paragraph{Cost and influence are mismatched.}
Object boxes and gripper coordinates account for about 42\% of the decoding passes of a full-trace policy (Appendix~\ref{app:matched}), yet making both stale costs only 0.8 points of gripper accuracy, with every interval spanning zero. Substituting boxes in closed loop changes success by at most 0.9 points, and coordinate effects stay within 2.1 points for a 7B checkpoint on LIBERO-90. This does not hold for every checkpoint: on LIBERO-Spatial, stale coordinates change 10--13\% of another 7B model's gripper predictions near switches (disagreement, not accuracy loss; Appendix~\ref{app:probes}).

\paragraph{The command is read with its rationale.}
A stale \textsc{Move} or \textsc{Move Reasoning} alone costs 4.8 or 4.4 points. Making both stale costs 20.0 points, more than the 9.2-point sum of their separate effects (post-hoc interaction $-10.8$ points, 95\% CI $[-15.3,-6.7]$; Appendix~\ref{app:probes}).

\paragraph{Earlier fields act through later text.}
Fixing all later fields, as above, measures only a direct effect. Following \citet{vig2020causal}, we also let the policy regenerate later text (total effect; Table~\ref{tab:mediation}). A stale \textsc{Subtask Reasoning} has no direct effect (0.0 points) but a total effect of $-8.7$ points, so it acts through the text it induces. As the two conditions use different references, their difference is not an identified indirect effect, and a field that looks inert need not be causally redundant.

\paragraph{From probes to an interface.}
These observations motivate a compact trace with three design choices. First, we stop generating object boxes and gripper coordinates, given their limited influence on the evaluated 1B policy; gripper position can instead be supplied as input (Section~\ref{sec:sparsespec}). Second, a stale \textsc{Subtask Reasoning} affects the action only when later text is regenerated, so we retain \textsc{Subtask} as a compact representation of task context and drop the earlier task fields; Section~\ref{sec:context} tests removing \textsc{Subtask} and restoring \textsc{Plan}. Third, we retain \textsc{Move} as the directly editable command. Its joint effect with the rationale, however, points to a tension between robustness and editability: redundant motion information may protect the action when one field is unreliable, yet blunt an intentional edit to a single field. We therefore keep the spatial clause of the rationale as a premise and drop its restatement of the motion.

\subsection{Stage 2: SparseSpec}
\label{sec:sparsespec}
\paragraph{Compact trace.}
We fine-tune MiniVLA-ECoT with LoRA~\citep{hu2022lora} to write the current \textsc{Subtask}, an optional premise and \textsc{Move} before the action tokens. The premise is the first spatial clause of \textsc{Move Reasoning} (\emph{``the bowl is to the left''}). During training it is kept when the subtask changes or the command mentions the gripper; at inference no rule is enforced, and the policy writes it on about a fifth of later decisions. Its choices only partly follow the training rule: it writes the premise on 54\% of later decisions where the rule fires and on 8\% where it does not (Appendix~\ref{app:premise}). Optionally, a per-task direct linear transform~\citep{hartley2004multiple} projects the end effector into the image and appends \texttt{GRIPPER: [x, y]} to the input, so that gripper position is given rather than generated. The \emph{Same input} variant omits this prompt.

\paragraph{Suffix speculation.}
The compact trace changes slowly. About 80\% of adjacent decisions share a subtask, and while grasping a bowl the command moves from \emph{move left} to \emph{move down} to \emph{close gripper}. Blindly repeating earlier text would disrupt gripper timing, so we use it only as a draft~\citep{leviathan2023speculative,oliaro2025suffixdecoding}. On the CPU we index the episode's earlier text, and a pool of the policy's own outputs on 73 training demonstrations, in $n$-gram dictionaries. The longest match (up to eight tokens) of the current suffix proposes the next tokens, starting from the previous decision's trace.

\paragraph{Verification.}
Given a confirmed prefix $y_{<i}$ and a draft $\hat y_{i},\dots,\hat y_{i+d-1}$, one GPU pass yields the greedy token at every draft position $j=0,\dots,d$:
\begin{equation}
g_{i+j}=\arg\max_{y}\,\pi_\theta\big(y\mid o_t,l,y_{<i},\hat y_{i:i+j-1}\big).
\label{eq:verify}
\end{equation}
We accept the longest draft prefix that agrees with $g$, append the greedy token at the first mismatch (or the bonus token $g_{i+d}$ if all agree), trim the key--value cache, and draft again. In Figure~\ref{fig:method}, the policy accepts \emph{move} but replaces \emph{down} with \emph{left}. Verification continues across \texttt{ACTION:} into the action tokens. The output thus equals greedy decoding in exact arithmetic (4,495/4,495 sequences in an fp32 audit). In deployed bf16, rounding differs: 74.4\% of \method's timing decisions are token-identical to greedy decoding (94.7\% of token positions agree), and the decoders reach different outcomes on 331 of 3,330 test episodes, with similar success (91.0\% vs.\ 91.2\%; Appendix~\ref{app:sd}). The method adds no parameters.

% ==============================================================================
\section{Experiments}
\label{sec:rq2}
\label{sec:setup}
We ask two questions: does the compact trace keep the policy's success at a lower cost, and does editing its command steer the robot?

\subsection{Setup}
\paragraph{Policies and data.}
All policies use MiniVLA-1B~\citep{belkhale2024minivla} and share the full ECoT initialization and LoRA recipe. We compare \method with full ECoT, Reasoning Dropout~\citep{chen2025ecotlite}, which acts without a trace, and Coconut-14~\citep{hao2024coconut}, which reasons in 14 latent steps, as well as three released external policies (Appendices~\ref{app:variants}, \ref{app:impl} and~\ref{app:external}).

\paragraph{Evaluation.}
Every policy runs the same 3,330 LIBERO-90 test episodes~\citep{liu2023libero} over 90 tasks, with a 400-step limit. We report success, forward passes per decision after the first, and latency per decision. We prespecified a 3-point noninferiority margin against Coconut-14 and use paired bootstrap intervals stratified by task, with Holm correction~\citep{holm1979simple} for secondary comparisons (Appendices~\ref{app:data}--\ref{app:timing}).

\begin{table*}[t]
\centering\small
\setlength{\tabcolsep}{4pt}
\resizebox{\textwidth}{!}{%
\begin{tabular}{@{}lllrlrr@{}}
\toprule
Method & Backbone & Interface & Success (\%) & Paired diff.\ [95\% CI] & Passes & ms/decision \\
\midrule
\multicolumn{7}{@{}l}{\emph{I. External VLA baselines (released checkpoints; \method $-$ baseline)}} \\
R\&B-EnCoRe \citep{ganai2026rnb} & MiniVLA-1B & object list ($\sim$87 tok.) & 85.0 & +6.0 [+4.6, +7.4] & --- & 1,687$^{\text{R3}}$ \\
InSpireVLA-1B \citep{zhang2026inspire} & MiniVLA-1B & spatial question--answer & 88.9 & +2.1 [+0.8, +3.4] & 8.7 & 207$^{\text{own}}$ \\
\midrule
\multicolumn{7}{@{}l}{\emph{II. Matched-backbone reasoning baselines (arm $-$ Coconut-14)}} \\
Full ECoT + LoRA & MiniVLA-1B & seven-field trace ($\sim$250 tok.) & 90.8 & $-$1.0 [$-$2.2, +0.3] & 238.8 & 4,450 \\
Dropout + gripper prompt & MiniVLA-1B & none (silent) & 90.7 & $-$1.1 [$-$2.3, +0.2] & 7.0 & 170 \\
Coconut, 14 thoughts & MiniVLA-1B & 14 latent thoughts & 91.7 & --- & 21.0 & 436 \\
Coconut, 2 thoughts (post-lock$^\ast$) & MiniVLA-1B & 2 latent thoughts & 92.7 & +1.0 [$-$0.1, +2.1] & 9.0 & 203 \\
\midrule
\multicolumn{7}{@{}l}{\emph{III. Proposed method (arm $-$ Coconut-14)}} \\
\textbf{\method} (speculative) & MiniVLA-1B & \fld{SUBTASK} + \fld{MOVE} (+ premise) & \textbf{91.0} & $-$0.8 [$-$2.0, +0.4] & \textbf{10.1} & \textbf{244} \\
\quad same checkpoint, greedy & MiniVLA-1B & same & 91.2 & $-$0.5 [$-$1.7, +0.7] & 29.3 & 588 \\
Same input, seeds 0/1 & MiniVLA-1B & same & 90.3 & $-$1.4 [$-$2.5, $-$0.4] & 10.2 & 257 \\
\bottomrule
\end{tabular}}
\caption{Task success and inference cost across 3,330 LIBERO-90 test episodes. Groups II--III share the same timing session. Passes exclude the first decision, while latency includes it. $^\ast$Post-lock exploratory. See Apps.~\ref{app:timing} and~\ref{app:ablation} for timing and seed details.}
\label{tab:main}
\end{table*}

\subsection{Same Success at a Fraction of the Cost}
\method solves 91.0\% of the test episodes, on par with full ECoT and Dropout (Table~\ref{tab:main}). Its paired difference from Coconut-14 is $-0.8$ points ($[-2.0,+0.4]$), and the one-sided lower bound of $-1.8$ points clears the prespecified margin; a second seed and the Same input variant also meet it (Table~\ref{tab:secondary}). \method outperforms InSpireVLA and R\&B-EnCoRe~\citep{zhang2026inspire,ganai2026rnb} and trails the larger MINT-4B~\citep{huang2026mint}, whose data and inputs differ (Appendix~\ref{app:external}).

The cost falls in two steps. Shortening the trace cuts forward passes per decision from 238.8 to 29.3 under greedy decoding, and suffix speculation brings them to 10.1, 95.8\% fewer than full ECoT. As complete systems, \method answers in 243.7\,ms per decision against 4,449.7\,ms ($18.3\times$), but this comparison also changes the decoder and the gripper input.

\paragraph{Matched comparison.}
In a post-lock follow-up, we give the full and compact LoRA policies the same inputs (RGB images and instruction only) and the same speculative decoder (Table~\ref{tab:matched}). With speculation on both, the compact policy still runs $3.12\times$ as fast ($[2.73,3.48]$), and its success is equivalent to full ECoT within 2 points ($-0.45$ points, $[-1.77,+0.75]$, $p=0.0095$; Appendix~\ref{app:matched}).

\begin{table}[t]
\centering\small
\setlength{\tabcolsep}{2pt}
\begin{tabular*}{\columnwidth}{@{\extracolsep{\fill}}llrr@{}}
\toprule
LoRA target & Decoder & Success & ms/decision \\
\midrule
Full ECoT & Greedy & 90.78\% & 4,172.6 \\
Full ECoT & SD & 90.99\% & \textbf{739.7} \\
Compact & Greedy & 91.17\% & 588.1 \\
Compact & SD & 90.54\% & \textbf{236.7} \\
\bottomrule
\end{tabular*}
\caption{\textbf{Matched comparison} (post-lock, seed 0). Both LoRA policies receive RGB and instructions only; SD is speculative decoding. Latency comes from a separate timing session (Appendix~\ref{app:matched}).}
\label{tab:matched}
\end{table}

The editable command has a price. Against Dropout with the same prompt and decoder, \method adds 3.5 passes and 71\,ms per decision, and truncating Coconut to two latent steps without retraining is faster still (Table~\ref{tab:main}; Appendix~\ref{app:coconut}). Neither alternative, however, leaves a command to edit. The next experiment asks what that command buys.

\subsection{Editing the Command Steers the Robot}
\paragraph{Protocol.}
We restore simulator snapshots from \method and released full ECoT by replaying their actions, then continue each snapshot under three arms for $H$ decisions: natural execution, a sham and an edit. A direction edit flips the first direction word of \textsc{Move} (\emph{left}~$\to$~\emph{right}) and counts a reversal if the robot moves the requested way. A grasp edit issues \emph{open gripper} at grasp onset and counts a release if the final aperture reaches 60\,mm. The protocol, endpoints and four primary tests were fixed before any rollout (Appendix~\ref{app:hitl}).

\begin{figure*}[t]
  \centering
  \includegraphics[width=\textwidth]{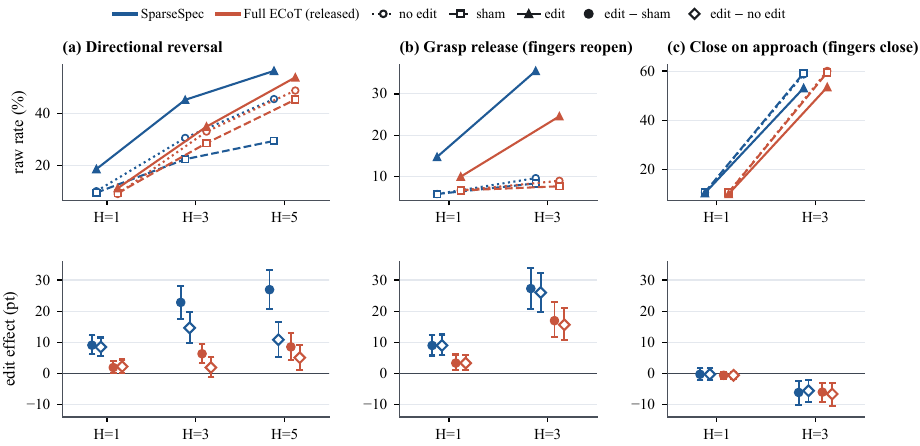}
\caption{Closed-loop edits (8,344 rollouts, trials 0--1 of all 90 tasks). Top: natural execution, a sham that repeats the original command, and an edit held for $H$ decisions. Bottom: edit effect against each control (95\% task-clustered intervals). Each policy uses its own eligible snapshots (317--342 direction, 301--312 grasp, 333--360 approach).}
  \label{fig:steer}
\end{figure*}

\paragraph{Results.}
After three edited decisions, \method reverses direction in 45.3\% of runs, 22.8 points above sham ($[17.5,28.2]$) and 14.6 above natural execution, and releases its grasp 27.2 points more often than under sham ($[20.7,34.0]$; Figure~\ref{fig:steer}). All four primary tests survive Holm correction. Released full ECoT responds less, especially to direction edits. Neither policy closes earlier when asked to during approach (Figure~\ref{fig:steer}c).

\paragraph{Matched fine-tuning.}
The two policies above also differ in training and gripper input. We therefore fine-tune the same checkpoint on full or compact traces, with and without the prompt, and compare their gains over sham on the 303 reversal and 262 grasp snapshots where all four are eligible (Table~\ref{tab:interfaces}A). The compact policies' reversal gain exceeds the full policies' by about 14 points, and their release gain by 21.4 and 12.2 points; all four intervals exclude zero. Seed-1 checkpoints of both compact policies reproduce their effects within 3 points (Appendix~\ref{app:followup}). The same edit thus takes effect more often in a compact trace. Section~\ref{sec:rq3} asks why.

\begin{table}[t]
\centering\small
\setlength{\tabcolsep}{3pt}
\begin{tabular*}{\columnwidth}{@{\extracolsep{\fill}}lcc@{}}
\toprule
\multicolumn{3}{@{}l}{\textbf{A. Compact minus full LoRA}, edit $-$ sham}\\
Endpoint & No prompt & Gripper prompt\\
\midrule
Reverse, $H{=}1$ & +7.3 [2.7, 12.0] & +4.3 [0.7, 7.7]\\
Reverse, $H{=}3$ & +13.9 [7.5, 20.4] & +13.5 [7.5, 19.6]\\
Release, $H{=}3$ & +21.4 [14.3, 28.7] & +12.2 [5.9, 18.8]\\
\midrule
\multicolumn{3}{@{}l}{\textbf{B. Intervention minus natural execution}, $H{=}3$}\\
Interface & Reversal & Release\\
\midrule
Dropout input & +21.2 & +16.1\\
Coconut-2 input & +18.9 & +6.4\\
\method input & +24.7 & +18.3\\
\method \fld{MOVE} & \textbf{+27.4} & \textbf{+26.2}\\
Full ECoT \fld{MOVE} & +1.9 & +15.4\\
\bottomrule
\end{tabular*}
\caption{Effects in percentage points. A compares sham-adjusted effects across four matched models (post-lock, 303 reversal and 262 grasp snapshots, 95\% task-clustered intervals). B compares five interfaces on 1,354 reversal and 1,043 grasp snapshots from eight trials per task and source. Input replaces the instruction. Full ECoT in B is the released policy.}
\label{tab:interfaces}
\end{table}

% ==============================================================================
\section{Analysis}
\label{sec:rq3}

\subsection{What Weakens an Edit in a Full Trace?}
Section~\ref{sec:rq1} showed that making \textsc{Move} and its rationale stale together disrupts the action more than their separate effects add up to. Could the same coupling weaken an intentional edit to \textsc{Move} alone? In a full trace, the edited \textsc{Move} is preceded by its rationale (\textsc{Move reasoning}), which the edit leaves untouched. This rationale usually restates the original command. On the snapshots of Table~\ref{tab:interfaces}A, it names the edited direction in over 91\% of reversal snapshots and a closing word (\emph{close}, \emph{grasp}, \emph{grip}) in about 70\% of grasp snapshots (Table~\ref{tab:rationale}). After an edit, the policy thus reads \emph{``\ldots so moving left will align it. \textsc{Move}: move right''}.

To test whether this leftover rationale weakens the edit, we add two arms for each full-trace policy (post-lock, exploratory): the edit plus a rationale rewritten to agree with it (\emph{left}$\to$\emph{right}, \emph{close}$\to$\emph{open}, \emph{grasp}$\to$\emph{release}), and the edit with the rationale deleted (Table~\ref{tab:rationale}). Both raise reversal: rewriting by 8.6 and 4.6 points ($[4.9,12.4]$ and $[0.3,8.9]$), deleting by 8.9 and 6.6 points, bringing the full policies to 42--46\%, close to the compact policies' 46.2\%. For release, rewriting does not help ($+1.5$ and $-0.4$ points), but deleting the rationale raises the rate from 17.2\% to 43.1\% and from 20.6\% to 36.3\% ($+26.0$ points $[18.8,33.5]$ and $+15.6$ points $[9.0,22.0]$), matching or exceeding the compact policies (36.6\% and 32.8\%). Deleting the rationale alone also lowers the sham reversal rate, by 6.6 and 7.9 points; against this matched sham, the edit gains 25.1 and 24.4 points, as much as in the compact policies (23.4 points).

These results suggest that the rationale left in a full trace accounts for much of the compact advantage in Table~\ref{tab:interfaces}A. Editing \textsc{Move} alone still works in a full trace, only less well. For direction edits, rewriting the rationale helps about as much as deleting it, consistent with conflicting motion descriptions weakening the edit. For release, only deletion helps, leaving open whether residual grasp-related wording or the shorter context explains the gain (Appendix~\ref{app:followup}). \method's premise sits in the same position but keeps only the scene fact (\emph{``The cabinet is positioned to the left of the robot''}). It mentions the edited word in only 1.5\% of direction and 6.2\% of grasp snapshots of Figure~\ref{fig:steer} (Appendix~\ref{app:followup}), so the premise rarely repeats the motion that \textsc{Move} states.

\begin{table}[t]
\centering\small
\setlength{\tabcolsep}{3pt}
\begin{tabular*}{\columnwidth}{@{\extracolsep{\fill}}lcccc@{}}
\toprule
& \multicolumn{2}{c}{Reversal} & \multicolumn{2}{c}{Release}\\
\cmidrule(lr){2-3}\cmidrule(l){4-5}
Gripper prompt & no & yes & no & yes\\
\midrule
\multicolumn{5}{@{}l}{\emph{Full trace}}\\
Sham & 27.1 & 27.1 & 7.6 & 5.7\\
Edit \textsc{Move} & 36.6 & 37.0 & 17.2 & 20.6\\
\quad + rewrite rationale & 45.2 & 41.6 & 18.7 & 20.2\\
\quad + delete rationale & 45.5 & 43.6 & \textbf{43.1} & \textbf{36.3}\\
Rationale restates edit & 92.4 & 91.5 & 69.7 & 73.4\\
\midrule
\multicolumn{5}{@{}l}{\emph{Compact trace}}\\
Sham & 22.8 & 22.8 & 5.7 & 5.7\\
Edit \textsc{Move} & \textbf{46.2} & \textbf{46.2} & 36.6 & 32.8\\
\bottomrule
\end{tabular*}
\caption{What weakens an edit in a full trace (\%, $H{=}3$; 303 reversal and 262 grasp snapshots of Table~\ref{tab:interfaces}A; post-lock, exploratory). Rewriting or deleting the rationale (\textsc{Move reasoning}) accompanies the same \textsc{Move} edit. Restates: share of snapshots whose rationale contains the edited direction word or a closing word.}
\label{tab:rationale}
\end{table}

\subsection{What Context Does the Command Need?}
\label{sec:context}
\paragraph{Task context.}
The command is read in the compact policy too: a stale \textsc{Move} costs 9.4 points of gripper accuracy near switches (Table~\ref{tab:probess}). To find what context it needs, we retrain with different fields (Table~\ref{tab:ablation}). Without the premise or prompt, dropping \textsc{Subtask} lowers two-seed mean success from 89.1\% to 87.5\% ($-1.62$ points, $[-2.73,-0.56]$, exploratory).

\paragraph{Selective spatial context.}
Adding the premise and the gripper prompt improves success by 1.6 points ($[+0.8,+2.5]$), and the premise alone contributes 1.1 points with the prompt and 1.2 without it. \method chooses whether to write the premise, doing so on about a fifth of later decisions (Section~\ref{sec:method}). Is this choice informative? In post-lock exploratory tests on held-out frames, deleting a premise that the policy would have written lowers gripper accuracy near switches by 3.9 points $[1.1,6.9]$, whereas forcing one where it would not have changes accuracy by only $+0.8$ points $[-2.0,+3.4]$. A policy retrained to write the premise at every decision solves 91.1\% of the test episodes ($+0.15$ points $[-1.05,+1.35]$ vs.\ \method), but needs 11.9 instead of 9.9 passes per decision after the first in the same test logs. The learned gate thus drops the premise mostly where removing it costs little, and saves about a sixth of the passes (Appendix~\ref{app:followup}).

\paragraph{Planning context.}
Restoring \textsc{Plan} yields no clear gain (90.96\% to 90.45\%, $p=0.43$, post-lock, seed 0) while raising first-decision latency from 327.7 to 385.8\,ms (Appendix~\ref{app:ablation}). Together, these results support keeping task and spatial context, with the premise generated selectively.

\subsection{Does the Command Need to Be Words?}
If edits work only because the command is short and precedes the action, any vocabulary might serve. We retrain \method with the same recipe and seed (single seed), rewriting each \textsc{Move} into semantic symbols (\emph{move down and forward} $\to$ \texttt{<Z\_NEG> <X\_NEG>}) or into arbitrary codes over the same primitives (\texttt{<C7> <C8>}). Semantic symbols match words in success and in both closed-loop edits, and all three variants need similar passes. Arbitrary codes keep directional control (22.8 vs.\ 23.4 points for words), but they lower success by 1.3 points (McNemar $p=0.043$) and cut the release effect from 27.1 to 11.8 points (Appendix~\ref{app:followup}). This asymmetry suggests that command semantics matter more for some actions than for others. Words additionally let users read and edit commands without a codebook.

\subsection{Why Edit the Command?}
Editing \textsc{Move} leaves the task instruction intact. Could replacing the instruction work as well? Across Dropout, Coconut-2 and \method (Table~\ref{tab:interfaces}B), editing \method's \textsc{Move} gives the largest gains over natural execution: 2.7 points more reversal than replacing its own instruction ($[0.4,4.3]$) and 7.9 points more release, 10.1 more than replacing Dropout's (Appendix~\ref{app:hitl}). Coconut-2, steerable only through its instruction, responds least to a release request.

\textsc{Move} is an imperfect narration: a rule that reads the decoded actions describes motion more accurately (micro-F1 87.5 vs.\ 77.1; Table~\ref{tab:steer}), and \textsc{Move} says \emph{close gripper} at 55.8\% of closure onsets (1.8\% false alarms). Editing it there still raises the release rate by 29.3 points over sham (Appendix~\ref{app:followup}), so the command is an imperfect monitor but an effective handle. A successful local edit need not complete the task: a scripted supervisor gave no significant net gain in success on replay (Appendix~\ref{app:hitl}).

% ==============================================================================
\section{Conclusion}
\label{sec:conclusion}
In simulation, changing \textsc{Move} to \emph{open gripper} made the robot more likely to open its gripper at grasp onset, without changing the task instruction.

Our findings suggest a tension between robustness and editability in embodied reasoning. Jointly perturbing a motion command and its rationale disrupts action prediction more than the sum of their separate effects. In closed loop and under matched fine-tuning, command edits take effect more often in compact traces than in full ones, and removing the rationale from full traces substantially narrows this gap. \method retains an editable command and selectively generates spatial context without repeating the motion recommendation. With matched inputs and decoding, a compact policy runs $3.12\times$ as fast as full ECoT at equivalent task success. Whether improved local controllability translates into more reliable task completion remains open.

% ==============================================================================
\RemoveFromHook{para/begin}[prose]
\spaceskip=0pt
\clearpage
\section*{Limitations}
\label{sec:lim}

\paragraph{Scope.}
All closed-loop results are simulated (LIBERO-90, plus exploratory $\pm$8\,cm displacement and zero-shot LIBERO-Goal tests, App.~\ref{app:ood}); real robots, long horizons and clutter may rely on fields we removed.
The four main compact variants have two training seeds. The plan, matched-target, rationale, vocabulary and premise-gate follow-ups use seed 0. Episode bootstraps do not capture training variance.
The gripper prompt requires camera calibration and inference-time EEF state (the Same input variant omits it).

\paragraph{Causal probes.}
Direct and total effects use different references (teacher-forced vs.\ regenerated later text), so their difference is not an identified indirect effect, and the removed fields need not be causally redundant.
Probe demonstrations were held out from adaptation. Prior exposure during base training is unknown. Free-motion accuracy is near ceiling.
The 7B LIBERO-90 checkpoint tests only \fld{SUBTASK}, and a 7B LIBERO-Spatial checkpoint is sensitive to coordinates.

\paragraph{Cost.}
The matched timing follow-up covers only training seed 0. Training targets and learned weights change together, so the comparison cannot isolate the effect of shortening text alone. The full model with a gripper prompt served only as a timing control here. Other GPU processes were present at the start of every round. We detected competing computation in 1 of 1,656 rounds. Shorter bursts may have escaped sampling.
Passes are sequential calls of unequal size, and milliseconds depend on our eager PyTorch stack and host load; we compare milliseconds only within a session.
Coconut truncation was evaluated without retraining and, on the test states, after the protocol lock; the readability overhead is specific to our tokenizer and hardware.
External timing comparisons require separate sessions, except for the R3 pairing with R\&B.

\paragraph{Interventions.}
Figure~\ref{fig:steer} and Table~\ref{tab:interfaces}A use two trials per task and source. Table~\ref{tab:interfaces}B uses eight. Replay reproduced the first image in 98.6\% of the 8,344 rollouts in Figure~\ref{fig:steer}. A sustained sham can suppress natural reversals, and instruction replacement can change the task goal. These local endpoints do not measure goal preservation or human supervision efficiency. Supplementary paired contrasts in the intervention study are unadjusted for multiple comparisons.

\bibliography{references}

\appendix
% ==============================================================================
\section{Variants, Checkpoints and Timing Sources}
\label{app:variants}

\paragraph{Backbone and released checkpoints.}
MiniVLA uses Qwen2.5-0.5B~\citep{qwen2025qwen25} and DINOv2/SigLIP~\citep{oquab2024dinov2,zhai2023siglip}; VQ-BeT~\citep{lee2024vqbet} encodes ten control steps as seven tokens. The released checkpoints \texttt{RHYu2233/ecot-libero90} and \texttt{RHYu2233/latent-ecot-coconut-libero90} achieve 89.4\% and 91.6\% on development states 0--9 ($n=900$).

Table~\ref{tab:variants} summarizes policy variants and timing sources.
Each success number comes from the listed checkpoint and decoder; each latency comes from the listed session.
No timing is transferred between checkpoints.
Pass counts are deterministic counts and are comparable across sessions; milliseconds are compared only within a session.

\begin{table*}[t]
\centering\scriptsize
\setlength{\tabcolsep}{3pt}
\resizebox{\textwidth}{!}{%
\begin{tabular}{@{}lllllll@{}}
\toprule
Variant & Checkpoint & Decoder (success) & Inputs & Precision & Success splits & Timing \\
\midrule
Full ECoT (released) & \texttt{ecot-libero90} step 100k & greedy & RGB + instr. & bf16 & dev 0--9, held-out 10--12 & P0 (\texttt{fn\_ar}); R3; A5 \\
Full ECoT + SD & same & ReCheck SD & RGB + instr. & bf16 & dev, held-out & P0 (\texttt{fn\_sd}); A5 \\
Full ECoT + LoRA (F) & \texttt{rv\_fn\_ep2} & greedy & RGB + instr. & bf16 & all 50 states (test 13--49) & R3; A5 (not in P0) \\
Full ECoT + LoRA + GRIPPER & LoRA, seed 0 & greedy & + gripper prompt & bf16 & dev, held-out, snapshots & \begin{tabular}[t]{@{}l@{}}Not timed in P0/R3/A5.\\See Table~\ref{tab:conditions} for follow-up timing.\end{tabular} \\
No trace & released full ECoT & forced \fld{ACTION:} & RGB + instr. & bf16 & dev, held-out & P0 (\texttt{skip}) \\
\method seed 0 (A, A0) & \texttt{p3stateless\_ep2} & SD (A) / greedy (A0) & + gripper prompt & bf16 (fp32 audit) & all 50 states & P0 (\texttt{sl\_sd}, \texttt{sl\_ar}, fp32); R3; A5 \\
\method seed 1 (A1) & \texttt{rv\_sl\_s1\_ep2} & SD & + gripper prompt & bf16 & all 50 states & A5 (own history) \\
Same input (I0, I1) & \texttt{rv\_si\_ep2}, \texttt{rv\_si\_s1\_ep2} & SD & RGB + instr. & bf16 & test 13--49; OOD; Goal & A5 (own history) \\
Gripper only (G0, G1) & \texttt{p4grip\_ep2}, \texttt{rv\_grip\_s1\_ep2} & SD & + gripper prompt & bf16 & all 50 states & A5 (own history) \\
Bare (B0, B1) & \texttt{p4bare\_ep2}, \texttt{rv\_bare\_s1\_ep2} & SD & RGB + instr. & bf16 & all 50 states & A5 (own history) \\
MOVE-only (seeds 0/1, post-lock) & MOVE-only LoRA & SD & RGB + instr. & bf16 & test 13--49 & A5 (seed 0 only) \\
\method + \fld{PLAN} (post-lock) & Plan LoRA, epoch 2 & SD & + gripper prompt & bf16 & test 13--49 & paired plan session \\
Reasoning dropout + GRIPPER (R) & \texttt{rv\_dg\_ep2} & forced \fld{ACTION:}, greedy & + gripper prompt & bf16 & all 50 states & P0 (\texttt{drop\_nr}; SD: \texttt{drop\_sd}); A5 \\
Coconut-14, release path & step 140k & 26-pass release & RGB + instr. & bf16 & dev & P0 (\texttt{coconut}) \\
Coconut-14, streamlined (B) & step 140k & 21-pass streamlined & RGB + instr. & bf16 & all 50 states & P0 (\texttt{coc\_k14}); R3; A5 \\
Coconut $k{<}14$ (truncated) & step 140k & streamlined, $k$ thoughts & RGB + instr. & bf16 & dev ($k{=}0\ldots10$); test $k{\in}\{0,2,4\}$ post-lock & P0 (\texttt{coc\_k*}); A5 ($k{=}2$) \\
Stateful DELTA-ECoT & DELTA-ECoT LoRA & SD & + gripper prompt & bf16 & dev, held-out & busier earlier session \\
\midrule
R\&B-EnCoRe (object list) & released & native, $H{=}8$ & official & official & test 13--49 & R3 \\
InSpireVLA-1B & \texttt{minivla-inspire-libero-90} & official & official & official & test 13--49 & own session \\
MINT-4B & \texttt{MINT-libero-130} & official & official & fp32 & test 13--49 & own session \\
\bottomrule
\end{tabular}}
\caption{Variant audit. P0 ran 207 decisions on an idle host (median load 4.1). Controlled rerun R3 (2026-12-13) was 10--13\% slower. A5 (2026-12-14, post-lock, shared host) timed all matched arms in Table~\ref{tab:main} on the same decisions (Table~\ref{tab:a5}). ``Own history'' uses each checkpoint's greedy history and draft pool. Ratios are within-session. Full ECoT uses 238.8 steady calls with LoRA and 222.4 as released. The matched post-lock timing study is reported separately in Appendix~\ref{app:matched} and Tables~\ref{tab:conditions}--\ref{tab:paired}. Arm identifiers are local to each study.}
\label{tab:variants}
\end{table*}

% ==============================================================================
\section{Implementation Details}
\label{app:impl}

\paragraph{Training.}
Our adapted variants fine-tune the third-party MiniVLA-ECoT checkpoint (100k steps) with rank 32, $\alpha{=}64$ (17.6M parameters) on the query, key, value, output and MLP projections, plus the 27.6M-parameter projector, for 31,534 steps of batch 32 (1,009,088 samples).
The training loader uses the first 95\% of the \texttt{libero\_lm\_90} training split; frames without reasoning annotations are dropped, leaving $\sim$505k annotated frames, so training makes two passes over the annotated frames.
Peak learning rate is $2{\times}10^{-4}$ ($2{\times}10^{-5}$ for the projector), with 300 warm-up steps and cosine decay to 10\%; seed 0 unless stated.
Task~51 is the one LIBERO-90 task without reasoning annotations; it contributes no training frames to any LoRA variant but is evaluated in all 3,330-episode tests (90 tasks).
Analyses that need annotations (task-length strata, App.~\ref{app:ablation}) use the 89 annotated tasks.
Wall-clock training time on one A800: \method 5.18\,h, Gripper only 5.24\,h, Bare 4.75\,h, DELTA-ECoT 6.67\,h, CLEAN-SFT 6.59\,h, full trace 8.27\,h, Same input 5.75\,h.
For reasoning dropout, each training answer is replaced by a direct \fld{ACTION:} target with probability 0.5 (505,109 samples kept their trace).

\paragraph{Gripper prompt.}
The per-task DLT is fit on EEF positions and annotated gripper pixels from the training split; that fit may include the held-out probe demonstrations, so its 1.90\,px MAE may be slightly optimistic for them.
At inference it needs the EEF position from the simulator state, which a real robot would read from proprioception.

\paragraph{Coconut decoding.}
The release runs a prefill and 13 further single-vector passes over 14 latent positions, one pass over end-of-thought, and decodes 12 tokens until EOS (26 passes); on 360 recorded decisions it always wrote \fld{ACTION:} and a space before the 7 action tokens.
The streamlined path reads that prefix inside the final latent pass and stops after the 7 action tokens (21 passes), matching the release path on 360/360 decisions in fp32 and 82\% in bf16.
Development runs of Coconut use the release path.

\paragraph{Digit substitution.}
For DELTA-ECoT, whose first trace contains coordinates, treating digit-for-digit mismatches as substitutions lowers first-decision passes from 49.7 to 35.5 without changing outputs (100/100 in fp32).

% ==============================================================================
\section{Data Splits, Probe Frames and Draft Pool}
\label{app:data}

\paragraph{Probe frames.}
The \texttt{libero\_lm\_90} release has a single training split of 3,917 demonstrations.
LoRA training uses its first 95\%; probe frames come from the last 5\% (\texttt{train[95\%:]}, 196 demonstrations, 28,977 frames).
Sampling with seed 0 drew 800 event frames and 600 free-motion frames from 185 of these demonstrations.
The tasks appear in training, while the sampled demonstrations are held out from LoRA adaptation.
The released full-ECoT and 7B checkpoints were trained by third parties; we cannot verify whether their training included these demonstrations.

\paragraph{Draft pool.}
The 73-demonstration pool consists of the \method seed-0 checkpoint's own greedy outputs, every 10 steps, on the first demonstration of each of the 73 distinct instruction strings in the \texttt{libero\_lm\_90} training split (in dataset order).
No simulator test states are involved.
None of the 73 pool demonstrations is among the 185 probe demonstrations (matched by file and demonstration id).
Each speculative variant uses its own pool. The original protocol and addendum record the pool hashes for the locked comparisons.

\paragraph{Episode counts.}
Test: 90 tasks $\times$ 37 initial states (13--49) = 3,330; development: states 0--9 (900); held-out development: states 10--12 (270).
Closed-loop box swaps used the 900 development episodes; OOD displacement used three trials per task (270) and the first trial (90) for the cross-model full ECoT comparison. A separate box intervention used trials 0, 3, 4 and 5 (360). LIBERO-Goal used 10 trials per task (100) and trials 0--4 (50) for full ECoT. The earlier, superseded scripted edits used trial 0 of each task; the matched closed-loop design used trials 0 and 1 of every task (App.~\ref{app:hitl}).

% ==============================================================================
\section{Evaluation Protocol and Secondary Tests}
\label{app:protocol}

The evaluation protocol is dated 2026-11-28, 02:01 UTC. The lock records checkpoint and harness hashes. A separate addendum records the Same input draft pools before that arm's test run.
It fixes the test set (states 13--49 of all 90 tasks, seed 7, 400-step limit), the primary analysis, the six secondary comparisons, Coconut's streamlined path, and the rule that crashes, parse failures and timeouts count as failures.
Sensitivity analyses for the primary comparison (2\,pt margin, Newcombe's method 10, Tango's score interval, failure-rate ratio) all agree with it.
In failure terms, the 3\,pt margin tolerates Coconut's 8.26\% failure rate rising to 11.26\% (a relative increase of up to 36\%; 24\% at 2\,pt); the observed failure-rate ratio is 1.09 [0.95, 1.26], so increases above about 26\% are ruled out but smaller ones are not.

\begin{table}[htbp]
\centering\scriptsize
\setlength{\tabcolsep}{2.4pt}
\resizebox{\columnwidth}{!}{%
\begin{tabular}{@{}llrrrc@{}}
\toprule
ID & Comparison (pre-specified test) & Diff.\ [95\% CI] & $p$ & Holm & Rejects \\
\midrule
S1 & A vs.\ A0, SD vs.\ greedy (2-sided McNemar) & $-$0.3 [$-$1.3, +0.8] & 0.66 & 1.00 & no \\
S2 & A1 vs.\ B (NI, 3\,pt) & $-$1.2 [$-$2.5, 0.0] & 0.003 & 0.012 & yes \\
S3 & mean(I0, I1) vs.\ B (NI, 3\,pt) & $-$1.4 [$-$2.5, $-$0.4] & 0.004 & 0.012 & yes \\
S4 & A vs.\ R (2-sided bootstrap) & +0.3 [$-$0.9, +1.5] & 0.63 & 1.00 & no \\
S5 & A vs.\ F (NI, 3\,pt) & +0.2 [$-$1.0, +1.4] & $<$0.001 & $<$0.001 & yes \\
S6 & mean(A, A1) vs.\ mean(B0, B1) (2-sided) & +1.6 [+0.8, +2.5] & $<$0.001 & 0.0015 & yes \\
\bottomrule
\end{tabular}}
\caption{Pre-specified secondary comparisons (Holm, family-wise $\alpha{=}0.05$). S1 and S4 are difference tests and were not significant; they do not establish equivalence. Post-lock $\pm$2\,pt TOST (task-stratified bootstrap, 20,000 replicates; audited in the follow-up): S1 $p{=}0.001$, S4 $p{=}0.003$, S5 $p{=}0.002$, primary $p{=}0.024$; S2, S3 and S6 are not equivalent at $\pm$2\,pt. Every entry was recomputed from the episode files with the locked script and matches the locked output exactly. Discordant episodes: S1 161/170, S4 212/202, primary 206/232.}
\label{tab:secondary}
\end{table}

Coconut truncation for $k{\in}\{0,2,4\}$ on states 13--49 was run after the lock with the same harness and states and is exploratory.
The protocol listed $k{<}14$ only as a development sensitivity analysis.

% ==============================================================================
\section{Timing Protocol}
\label{app:timing}

The P0 session ran with no other GPU process and median 1-minute host load 4.1: 59 first-decision and 148 later-decision jobs on recorded closed-loop inputs of \method (30 tasks), after 3 warm-up jobs, rotating every method per job.
Per-decision means weight first and later decisions by each method's closed-loop mean decisions per episode; ratios carry 4,000-replicate job-bootstrap CIs.
In fp32 (TF32 off), \method takes 472\,ms greedy and 225\,ms with speculation (207/207 identical decisions), and Coconut 343\,ms; in bf16, 74\% of \method's speculative decisions and 60\% of the released full ECoT's are token-identical to greedy.
The 16.1$\times$ ratio between the released full ECoT and \method divides unrounded means (3,306.3/205.7\,ms); against released full ECoT + SD (556\,ms) and \method greedy (485\,ms), \method is 2.7$\times$ and 2.4$\times$ faster.
OLS over all 1,242 bf16 text jobs gives 42.2 + 14.6$\cdot$passes + 0.013$\cdot$verified tokens ms ($R^2{=}0.997$; passes only 49.9 + 14.7$\cdot$passes); inside 130--350\,ms ($n{=}422$), MAE is 23.4\,ms, RMSE 32.8\,ms, local $R^2{=}0.71$.
The R3 session (same 207 jobs, 2026-12-13, GPU 2) measured \method 232.6\,ms, Coconut-14 386.5\,ms, full ECoT + LoRA 3,995\,ms [3,772, 4,215] (238.8 passes; 228.8 of them on text) and released full ECoT 3,597\,ms (222.4 passes); it ran about 10--13\% slower than P0, and an order effect between methods could not be excluded.

\paragraph{A5 session (post-lock).}
A post-lock session (2026-12-14, GPU 2) ran 17 arms on the same 207 jobs (after 3 warm-up jobs, method order rotated per job, batch 1).
Seed-1, Same input, Gripper only, Bare and MOVE-only checkpoints decided on their own greedy histories with their own drafting pools (\method seed 0 was run both ways: 248.8 vs.\ 243.7\,ms).
The host was shared with other users' jobs (median 1-minute load 36.4, range 25.6--39.8 with an amended load gate of 40), so absolute times are 15--29\% above P0; P0 and R3 values are kept and not merged.
Table~\ref{tab:a5} lists episode-weighted per-decision latency with 4,000-replicate job-bootstrap CIs and paired ratios to \method seed 0.
Checkpoint SHA-256 hashes are logged with the rows.

\begin{table}[t]
\centering\small
\setlength{\tabcolsep}{2.4pt}
\resizebox{\columnwidth}{!}{%
\begin{tabular}{@{}lrrr@{}}
\toprule
Arm & Steady passes & ms [95\% CI] & Ratio to \method [95\% CI] \\
\midrule
Coconut-14 (streamlined) & 21.00 & 436.2 [428.2, 444.3] & 1.790 [1.702, 1.878] \\
Coconut $k{=}2$ & 9.00 & 202.5 [198.0, 206.9] & 0.831 [0.788, 0.874] \\
Dropout, greedy & 7.00 & 170.1 [166.1, 174.3] & 0.698 [0.661, 0.736] \\
Dropout, SD & 6.62 & 172.6 [167.1, 178.2] & 0.708 [0.671, 0.746] \\
Full ECoT (released), greedy & 222.44 & 4,268.5 [3,967.2, 4,558.4] & 17.51 [16.05, 18.96] \\
Full ECoT (released), SD & 30.93 & 704.1 [651.4, 757.1] & 2.889 [2.654, 3.127] \\
Full ECoT + LoRA, greedy & 238.79 & 4,449.7 [4,194.3, 4,698.3] & 18.26 [16.94, 19.58] \\
\method s0, greedy & 29.27 & 588.0 [562.1, 615.8] & 2.413 [2.309, 2.522] \\
\method s0, SD (reference) & 10.12 & 243.7 [232.9, 255.6] & 1 \\
\method s0, SD, fp32 & 10.09 & 258.0 [248.1, 268.7] & 1.059 [1.035, 1.081] \\
\method s0, SD, own history & 10.12 & 248.8 [237.6, 260.2] & 1.021 [0.995, 1.047] \\
\method s1, SD & 10.05 & 249.2 [238.5, 260.5] & 1.022 [0.977, 1.068] \\
Same input s0 / s1, SD & 10.29 / 10.09 & 258.1 / 256.0 & 1.059 / 1.050 \\
Gripper only s0, SD & 9.24 & 227.6 [219.1, 236.3] & 0.934 [0.889, 0.978] \\
Bare s0, SD & 9.41 & 232.2 [223.4, 241.1] & 0.953 [0.906, 1.000] \\
MOVE-only s0, SD & 8.80 & 216.8 [208.9, 224.8] & 0.890 [0.841, 0.939] \\
\bottomrule
\end{tabular}}
\caption{A5 single-session timing (post-lock, shared host). MOVE-only $-$ Bare: $-$15.4\,ms [$-$25.8, $-$5.3]. Share of decisions whose SD output is token-identical to greedy decoding in bf16 on these jobs: \method 74.4\%, dropout 82.6\%, released full ECoT 59.9\%.}
\label{tab:a5}
\end{table}

Earlier busier-host sessions timed synchronous Fast-ECoT-style reuse at 1,741\,ms vs.\ 431\,ms for the Coconut release path, and DELTA-ECoT at 269 vs.\ 250\,ms.
We time synchronously, i.e.\ total inference compute rather than latency that could be hidden behind action execution \citep{lu2026tacitvla}; synchronously, one episode spends 3.3, 5.7 and 56.8\,s in inference (\method, Coconut-14, released full ECoT).

\subsection{Matched Timing and Closed-Loop Evaluation}
\label{app:matched}

\paragraph{Design.}
This post-lock follow-up crosses full and compact LoRA targets with greedy decoding and SD. Arms A/B and E/F use RGB and instructions alone. G/H and C/D add a gripper prompt (Table~\ref{tab:conditions}). B/F is the primary timing contrast. Each pair shares one seed-0 checkpoint. F scores 90.54\% at seed 0. Table~\ref{tab:main} reports 90.3\% for Same input averaged over two seeds.

Each checkpoint generated its own draft pool on the same 73 training demonstrations. We replayed identical observations using only that checkpoint's preceding greedy outputs as history. All seven full-trace fields were eligible for drafting, including coordinates. Decoding stopped at EOS, seven consecutive action tokens or the 512-token cap.

\paragraph{Paired timing.}
On one NVIDIA A800 80GB (bf16, batch 1, PyTorch 2.2.0, CUDA 12.1), we ran three warm-ups followed by the 207 A5 decisions (30 tasks, 59 first and 148 later decisions). Each arm occupied each of eight positions once in eight rounds per decision (13,248 measurements). CUDA-synchronized timing covered image encoding through action decoding, excluding history and index setup. We averaged repeats by decision and arm.

Before each round we required 12 seconds without observed competing GPU activity and a one-minute host load below 40. We sampled activity every second through one second after each round and detected competition in 1/1,656 rounds. We kept all rounds.

\paragraph{Weights and intervals.}
For arm $i$ with $W_i$ decisions per episode on average, first and later means receive weights $1/W_i$ and $1-1/W_i$. G/C and H/D use A's weights on both sides because G/H lack closed-loop data. We fixed weights and jointly resampled 30 tasks across arms with all their decisions (20,000 paired bootstrap draws, percentile 95\% intervals, Table~\ref{tab:ratios}). All ratios use unrounded times within one session.

\paragraph{Sensitivity to sampling.}
Using A's weights for both B and F gives 3.12$\times$ [2.73, 3.48]. Weighting the 207 decisions equally gives 3.24$\times$ [2.82, 3.65]. Both full decoders A and B naturally produced all seven fields on 184 decisions from 28 tasks, including 53 first decisions. On that output-selected subset, the equal-decision B/F ratio is 3.56$\times$ [3.29, 3.83]. The primary analysis retains all 207 decisions.

\paragraph{Decoder interaction.}
SD saves more time on the full target. The difference in savings $(A-B)-(E-F)$ is 3,081.49\,ms [2,536.11, 3,537.32]. The ratio of SD speedups $(A/B)/(E/F)$, equivalently $(A/E)/(B/F)$, is 2.27 [2.10, 2.45]. Thus SD narrows the latency gap between the two targets while leaving the compact policy faster. The system ratio A/D of 17.98$\times$ (4,172.6 vs.\ 232.0\,ms) is close to A5's 18.26$\times$ (4,449.7 vs.\ 243.7\,ms).

\paragraph{Counting calls.}
In separate profiling runs on all 207 decisions, we assigned each SD verification call to the field of the correction or bonus token, using the last emitted field at the sequence boundary. \fld{VISIBLE OBJECTS} and \fld{GRIPPER POSITION} together account for 3,875/9,261 calls in B and 3,856/9,149 in H. A call can verify several fields. These fractions do not estimate shares of latency or floating-point operations.

\paragraph{Paired success.}
We verified and reused A/C/D/F episodes and ran B/E on the same 90 tasks and 37 states per task (13--49, evaluation seed 7). After ten settling steps, policies had 400 steps in ten-step chunks. We kept parse failures and used the environment's completion signal. G/H were timed only.

Table~\ref{tab:paired} gives 95\% intervals from 20,000 paired bootstrap draws of 90 tasks, retaining all 37 episode pairs per task. Two-sided exact McNemar tests use discordant episodes without adjustment for within-task dependence. For equivalence we tested the 90 paired task-level differences against $\pm2$ percentage points using two one-sided one-sample $t$ tests (89 degrees of freedom). The larger $p$ must be below 0.05. Follow-up tests and intervals are unadjusted for multiplicity. Equivalence concerns rates, not individual outcomes.

% ==============================================================================
\section{Probe Details}
\label{app:probes}

\begin{table}[htbp]
\centering\scriptsize
\setlength{\tabcolsep}{3pt}
\resizebox{\columnwidth}{!}{%
\begin{tabular}{@{}lrrrr@{}}
\toprule
Replaced field(s), 1B & Flip 10-st & Flip st-1 & Post st-1 & Free L1 \\
\midrule
\fld{GRIPPER POSITION}, $t{-}10$ & $-$0.5 & +0.4 & +0.7 & +.0003 \\
\fld{VISIBLE OBJECTS}, $t{=}0$ & $-$0.5 & +0.4 & +0.7 & $-$.0013 \\
Both coordinates stale & $-$0.8 & +0.8 & +0.8 & $-$.0021 \\
Both coordinates, donor & $-$0.4 & +1.6 & +1.3 & $-$.0021 \\
\fld{SUBTASK REASONING}, $t{-}10$ & $-$0.1 & --- & +1.3 & $-$.0001 \\
\fld{SUBTASK}, $t{-}10$ & $-$1.4 & --- & 0.0 & $-$.0004 \\
\fld{MOVE REASONING}, $t{-}10$ & \textbf{$-$4.4} & --- & $-$2.6 & +.0150 \\
\fld{MOVE}, $t{-}10$ & \textbf{$-$4.8} & --- & \textbf{$-$9.9} & +.0156 \\
All four step-level fields & \textbf{$-$21.1} & \textbf{$-$14.8} & \textbf{$-$38.4} & +.0497 \\
No trace & \textbf{$-$16.6} & \textbf{$-$15.2} & --- & +.0343 \\
\bottomrule
\end{tabular}}
\caption{Direct stale-field probes on 1B ECoT: change in gripper accuracy (pt) on the 243 switch-adjacent frames (10-step and step-1), on the 151 post-switch frames (step-1), and free-motion L1 position error vs.\ the all-fresh trace. Bold: 95\% CI excludes zero.}
\label{tab:probe1b}
\end{table}
\paragraph{Joint motion substitution.}
The two source runs agree on fresh predictions across 1,399 paired frames, including all 243 switch-adjacent frames (133 demonstrations). With $A_{ij}$ denoting accuracy and $i,j$ indicating stale \fld{MOVE} and stale \fld{MOVE REASONING}, we compute $A_{11}-A_{10}-A_{01}+A_{00}$ within frames and resample demonstrations 10,000 times. Both stale fields come from the same earlier decision. Non-additivity describes the response to these substitutions and leaves the underlying mechanism open.
\paragraph{Matched direct vs.\ total effects (follow-up).}
Table~\ref{tab:mediation} recomputes both effects on the 235 switch-adjacent frames that have direct and total records (the 8 remaining switch-adjacent frames lie outside the event stratum on which total effects were run; no other exclusions), with bootstraps over the 132 demonstrations (10,000 replicates).
On 231 complete follow-up pairs after a \fld{PLAN} swap, restoring \fld{MOVE} alone from the unperturbed regeneration shifts gripper accuracy by $-$0.2 points [$-$1.1, +0.6]. Restoring three downstream fields together shifts it by $-$3.3 [$-$5.7, $-$0.9]. Mean seven-dimensional action distance to the annotated reference changes by +0.007 [$-$0.040, +0.053]. The timing shift does not establish general action recovery.
The two references differ: teacher-forced fresh text gives 90.9\% 10-step gripper accuracy on these frames, while the policy's own regeneration after an unmodified cut gives 73.9\% (after \fld{VISIBLE OBJECTS}), 72.8\% (after \fld{PLAN}) and 81.4\% (after \fld{SUBTASK REASONING}).
Total minus direct effect: \fld{PLAN} swap +4.1 [+1.5, +6.8], paraphrase +2.3 [$-$0.2, +4.8], \fld{VISIBLE OBJECTS} $t{=}0$ +2.0 [+0.3, +3.9], donor $-$0.4 [$-$3.6, +2.8], \fld{SUBTASK REASONING} $t{-}10$ $-$8.7 [$-$12.5, $-$5.4]; on step-1 accuracy only the last excludes zero ($-$8.9 [$-$13.9, $-$3.9]).
\fld{GRIPPER POSITION} is the last field before the action, so its total effect equals its direct effect ($-$0.6 [$-$1.5, 0.0]).
Because the references differ and later text is regenerated rather than intervened on, these differences are descriptive and are not natural indirect effects.

\paragraph{Substitution distances and xyz error.}
Over all 1,400 frames (switch-adjacent frames in parentheses), $t{-}10$ gripper pixels lie 10.3\,px (9.2) from the fresh value (median) and $t{=}0$ object centres 4.0\,px (2.2); same-task donors lie 53.1\,px (55.0) and 14.2\,px (14.4) away.
On switch-adjacent / post-switch frames, xyz L1 shifts are $-$0.0002 ($t{=}0$ objects) and +0.0025 / +0.0019 (donor objects; total effect $-$0.0043), vs.\ +0.0562 / +0.0637 for stale \fld{MOVE}+\fld{MOVE REASONING}.
Share of all 1,400 frames where the substitute differs ($t{-}10$ / first / donor): \fld{GRIPPER POSITION} 99/100/100\%, \fld{VISIBLE OBJECTS} 85/87/100\%, \fld{SUBTASK REASONING} 78/96/95\% (84\% on the 800 event frames), \fld{SUBTASK} 39/77/74\%, \fld{MOVE REASONING} 98/100/100\%, \fld{MOVE} 92/99/97\%.

\begin{table}[htbp]
\centering\scriptsize
\setlength{\tabcolsep}{2.5pt}
\resizebox{\columnwidth}{!}{%
\begin{tabular}{@{}lccc@{}}
\toprule
Replaced field(s) & 1B: flip, 10-step & 1B: post, step 1 & 7B: flip, step 1 \\
\midrule
\fld{GRIPPER}, $t{-}10$ & $-$0.5 [$-$1.4, 0.3] & +0.7 [0.0, 2.1] & $-$0.4 [$-$5.1, 4.2] \\
\fld{OBJECTS}, $t{=}0$ & $-$0.5 [$-$1.3, 0.3] & +0.7 [0.0, 2.1] & +1.2 [$-$3.5, 6.0] \\
Both stale & $-$0.8 [$-$1.9, 0.1] & +0.8 [$-$0.8, 2.4] & $-$1.2 [$-$6.5, 4.2] \\
\fld{GRIPPER}, donor & $-$0.5 [$-$1.3, 0.3] & +0.7 [0.0, 2.1] & +2.1 [$-$2.7, 6.8] \\
\fld{OBJECTS}, donor & $-$0.6 [$-$2.2, 1.0] & +0.7 [$-$1.4, 3.0] & +1.6 [$-$2.8, 6.3] \\
Both, donor & $-$0.4 [$-$1.9, 1.1] & +1.3 [0.0, 3.4] & $-$2.1 [$-$7.5, 3.1] \\
\fld{SUBTASK}, $t{-}10$ & $-$1.4 & 0.0 & \textbf{$-$22.6} [$-$30.7, $-$15.0] \\
No trace & \textbf{$-$16.6} & --- & \textbf{$-$11.9} [$-$18.8, $-$5.2] \\
\bottomrule
\end{tabular}}
\caption{1B and 7B LIBERO-90 ECoT models (change in gripper accuracy, pt, 95\% trajectory-bootstrap CI). The 7B model predicts 1-step actions and leaves \fld{SUBTASK REASONING}, \fld{MOVE REASONING} and \fld{MOVE} blank; 7B CIs are about $\pm$5\,pt, so 7B coordinate effects of several points cannot be excluded.}
\label{tab:probe7b}
\end{table}

\begin{table}[htbp]
\centering\scriptsize
\setlength{\tabcolsep}{2.5pt}
\resizebox{\columnwidth}{!}{%
\begin{tabular}{@{}lccc@{}}
\toprule
Replaced field(s), \method & Flip, 10-step & Post-flip, step 1 & Free L1 \\
\midrule
\fld{SUBTASK}, $t{-}10$ & $-$1.4 [$-$2.7, $-$0.3] & $-$2.0 [$-$4.5, 0.0] & +.0000 \\
\fld{MOVE}, $t{-}10$ & $-$9.4 [$-$13.7, $-$5.2] & $-$23.8 [$-$31.7, $-$16.4] & +.0341 \\
Premise dropped & $-$1.4 [$-$2.8, $-$0.3] & $-$1.3 [$-$3.5, 0.0] & +.0000 \\
All step-level, $t{-}10$ & $-$15.0 [$-$19.5, $-$10.4] & $-$33.1 [$-$41.7, $-$24.3] & +.0353 \\
\fld{GRIPPER} prompt, $t{-}10$ / donor & +0.1 [$-$0.6, 1.0] & 0.0 [0.0, 0.0] & $-$.0011/$-$.0014 \\
\bottomrule
\end{tabular}}
\caption{Stale-field probe on \method (change in gripper accuracy, pt, 95\% CI; free-motion L1 error). The premise appears on 628 of 1,400 frames (197 switch-adjacent).}
\label{tab:probess}
\end{table}

\paragraph{7B LIBERO-Spatial.}
A 7B OpenVLA-ECoT LIBERO-Spatial checkpoint populates all seven fields.
On 422 on-policy frames from its own rollouts on the 10 LIBERO-Spatial tasks (230 switch-adjacent), we measured how often a substitution \emph{changes} the predicted gripper command relative to the fresh trace (this is a prediction-change rate, not an accuracy change).
On switch-adjacent frames, stale \fld{GRIPPER POSITION} changes the command on 10.4\% [5.0, 15.5] of frames, stale \fld{VISIBLE OBJECTS} on 13.0\% [6.3, 19.5], mirrored coordinates on 13.5\%, stale \fld{SUBTASK} on 6.1\%, stale \fld{MOVE} on 5.7\%, all step-level fields on 10.0\%, and omitting the trace on 23.0\%.
Offline direction-word edits reverse this model's action on only 3.6\% of 83 frames.
For this model, coordinates are not inert, and the 1B LIBERO-90 pattern should not be assumed to hold across checkpoints or benchmarks.

% ==============================================================================

\paragraph{Closed-loop and cross-checkpoint checks.}
Could small errors accumulate? Across 900 development episodes, substituting same-task, mirrored, or cross-task boxes changes success by $-0.4$, $-0.9$, and $0.0$~pp. Post-hoc paired tests~\citep{schuirmann1987comparison} support equivalence within $\pm3$~pp for all three ($p=0.02,0.03,0.005$). Evidence for mirrored gripper coordinates remains inconclusive. In a separate test with displaced objects, equivalence remains unconfirmed for both mirrored and cross-task boxes (Appendix~\ref{app:ood}).

The 7B OpenVLA-ECoT model~\citep{kim2024openvla,touvron2023llama2} predicts one action at a time, so we compare first-step accuracy (Figure~\ref{fig:causal}b). On LIBERO-90, replacing \textsc{Subtask}, the only populated step-level field, costs 22.6~pp (95\% CI for the change $[-30.7,-15.0]$), whereas coordinate effects stay within 2.1~pp. The LIBERO-Spatial checkpoint is analysed above.

\paragraph{Joint motion-field results.}
On the same 243 frames, a stale command lowers accuracy from 90.45\% to 85.68\% with the current rationale, but from 86.05\% to 70.45\% with a stale rationale. The estimated interaction is $-10.82$~pp (95\% CI $[-15.3,-6.7]$, post-hoc analysis with 10,000 bootstrap draws over 133 demonstrations). The interaction persists at the first step ($-14.4$~pp $[-20.3,-8.3]$) but weakens across all 1,399 paired frames ($-3.3$~pp $[-4.6,-2.1]$).

\paragraph{How earlier fields shape later text.}
Fixing later fields can hide the influence of earlier ones. Following \citet{vig2020causal}, we compare supplying the original downstream text (direct effect) with letting the policy regenerate it (total effect). Both conditions are available for 235 of the 243 switch frames (Table~\ref{tab:mediation}). The other eight fall outside the event sample used for regeneration. Swapping the first and last \textsc{Plan} items changes accuracy by $+0.4$ and $+4.5$~pp $[+2.3,+6.9]$, respectively. Regeneration shifts closure timing, helping after switches but hurting before them. Replacing \textsc{Subtask Reasoning} yields $0.0$ and $-8.7$~pp. Because the two conditions use different baselines, subtracting their effects cannot isolate mediation. We test the resulting design choices by retraining policies (Section~\ref{sec:context}).

\begin{table}[htbp]
\centering\small
\setlength{\tabcolsep}{3.2pt}
\resizebox{\columnwidth}{!}{%
\begin{tabular}{@{}lrrrrr@{}}
\toprule
Substituted field (1B) & Differs & Direct & Total & T$-$D & Text chg. \\
\midrule
\fld{VISIBLE OBJECTS}, $t{=}0$ & 97 & $-$0.6 & +1.4 & \textbf{+2.0} & 53 \\
\fld{VISIBLE OBJECTS}, donor & 100 & $-$0.4 & $-$0.8 & $-$0.4 & 76 \\
\fld{PLAN}, first/last swapped & 100 & +0.4 & \textbf{+4.5} & \textbf{+4.1} & 97 \\
\fld{PLAN}, paraphrased & 100 & $-$0.4 & +1.9 & +2.3 & 80 \\
\fld{SUBTASK REAS.}, $t{-}10$ & 94 & +0.0 & \textbf{$-$8.7} & \textbf{$-$8.7} & 86 \\
\fld{MOVE}+\fld{MOVE REAS.}, $t{-}10$ & 100 & \textbf{$-$19.5} & --- & --- & --- \\
\bottomrule
\end{tabular}}
\caption{Direct and total effects on 1B switch-adjacent gripper accuracy (pt; bold: 95\% CI excludes zero; same 235 frames in every column). Direct: later fields teacher-forced fresh (reference 90.9\%). Total: the policy regenerates later fields (reference 73--81\% after regenerating from the unmodified prefix). Differs / Text chg.: \% of frames where the substitute differs / where the regenerated later text changes. T$-$D (total $-$ direct) compares effects with different references.}
\label{tab:mediation}
\end{table}

\section{Premise Gate at Inference}
\label{app:premise}

At inference nothing enforces the training rule; after \fld{SUBTASK}, the model emits either \fld{MOVE REASONING:} or \fld{MOVE:}.
Table~\ref{tab:premise} compares its choices against the training rule over all later decisions of the 1,170 development and held-out episodes.

\begin{table}[htbp]
\centering\scriptsize
\setlength{\tabcolsep}{2.5pt}
\resizebox{\columnwidth}{!}{%
\begin{tabular}{@{}lrrrrrr@{}}
\toprule
Decoder & Decisions & Written & Rule fires & P(w$\mid$rule) & P(w$\mid$no rule) & P(rule$\mid$w) \\
\midrule
Greedy & 18,220 & 20.3\% & 25.1\% & 54.5\% & 8.7\% & 67.7\% \\
SD & 18,133 & 19.9\% & 25.3\% & 54.2\% & 8.3\% & 68.9\% \\
Greedy, seed 1 & 18,629 & 22.6\% & 25.9\% & 58.7\% & 9.9\% & 67.4\% \\
SD, seed 1 & 18,370 & 22.4\% & 25.3\% & 59.0\% & 10.1\% & 66.5\% \\
\bottomrule
\end{tabular}}
\caption{Self-selected premise of \method (w: premise written). The rule fires via a changed \fld{SUBTASK} on 23\% and a gripper \fld{MOVE} on 8--9\% of decisions.}
\label{tab:premise}
\end{table}

% ==============================================================================
\section{Speculative vs.\ Greedy Runs and fp32 Audit}
\label{app:sd}

On the 270 held-out episodes (states 10--12), bf16 seed-0 \method succeeded in 87.0\% with SD vs.\ 91.9\% greedily, with 21 SD-only failures (8 in the reverse direction) across 19 tasks ($\le$2 per task).
In 86\% of differing episodes (83\% of discordant ones) the first divergence is an action token (median decision 2), with median L1 difference 0.018 vs.\ 0.109 between consecutive steps, i.e.\ bf16 near-ties.
The gap does not recur on seed 1 (91.1\% vs.\ 90.7\%), states 3--9 (91.3\% vs.\ 90.3\%) or the test (91.0\% vs.\ 91.2\%), but on the test the two decoders still disagree on 331 episode outcomes (161 vs.\ 170).
In fp32 (TF32 disabled), \method + SD and greedy both score 91.5\% (247/270) on the held-out episodes, with 270/270 identical outcomes and step counts.
All 4,495 generated token sequences match, including both text and action tokens. All 4,495 recorded eight-dimensional state vectors and all 4,493 available $10\times7$ action chunks agree in shape, dtype and bytes. Two decision pairs lack a chunk on both sides. The vectors record only part of the simulator state. Separately, 207/207 fp32 timing decisions were token-identical.

\paragraph{Matched decoder audit (post-lock follow-up).}
We also compared greedy and SD outputs on the 207 timing decisions for each checkpoint in App.~\ref{app:matched}. In fp32 with TF32 disabled, A/B, C/D, E/F and G/H each matched on 207/207 complete sequences (828/828 pairs). All text spans, action-token sequences and decoded action arrays matched. We keep this audit separate from the 4,495 sequences above.

In bf16, the counts below require exact agreement for the indicated output on a decision (out of 207 per row). The final column divides matching positions by the sum of pairwise maximum lengths.
\begin{center}
\small
\setlength{\tabcolsep}{2pt}
\begin{tabular*}{\columnwidth}{@{\extracolsep{\fill}}lrrrrr@{}}
\toprule
Pair & Full & Text & Action IDs & Arrays & Positions \\
\midrule
A/B & 146 & 185 & 151 & 151 & 98.145\% \\
C/D & 154 & 199 & 154 & 154 & 94.667\% \\
E/F & 149 & 189 & 149 & 149 & 91.851\% \\
G/H & 152 & 179 & 162 & 162 & 98.376\% \\
\bottomrule
\end{tabular*}
\end{center}
Action IDs require all seven tokens to match. Arrays require bytewise agreement after decoding. We evaluate closed-loop success separately.

% ==============================================================================
\section{Task Length and Stage-1 Ablation}
\label{app:ablation}

\begin{table}[htbp]
\centering\scriptsize
\setlength{\tabcolsep}{3pt}
\resizebox{\columnwidth}{!}{%
\begin{tabular}{@{}lccc@{}}
\toprule
& Short & Medium & Long \\
\midrule
Demonstration length (steps) & 75--126 & 127--151 & 152--257 \\
\method & 92.4 & 93.3 & 87.4 \\
Coconut & 92.7 & 94.2 & 88.8 \\
Reasoning dropout & 93.3 & 92.4 & 86.7 \\
Full ECoT + LoRA & 93.2 & 93.4 & 86.1 \\
\method $-$ Coconut & $-$0.3 [$-$2.3, 1.7] & $-$0.9 [$-$2.7, 0.9] & $-$1.4 [$-$3.7, 0.9] \\
\method $-$ full ECoT + LoRA & $-$0.7 [$-$2.6, 1.2] & $-$0.1 [$-$1.9, 1.8] & +1.3 [$-$1.1, 3.7] \\
\bottomrule
\end{tabular}}
\caption{Test success by task length (exploratory): the 89 annotated tasks grouped by median demonstration length (30/30/29 tasks).}
\label{tab:length}
\end{table}

\begin{table}[htbp]
\centering\scriptsize
\setlength{\tabcolsep}{3pt}
\resizebox{\columnwidth}{!}{%
\begin{tabular}{@{}lccc@{}}
\toprule
Variant (3,330-ep test, SD, \%) & Seed 0 & Seed 1 & Both \\
\midrule
\method (gripper + premise) & 91.0 & 90.5 & 90.7 \\
Same input (premise only) & 90.5 & 90.1 & 90.3 \\
Gripper only & 89.8 & 89.5 & 89.6 \\
Bare (neither) & 88.7 & 89.5 & 89.1 \\
Both additions (S6) & +2.3 & +1.0 & +1.6 \\
Premise, with / without gripper (expl.) & +1.2 / +1.9 & +1.0 / +0.5 & +1.1 / +1.2 \\
Gripper, with / without premise (expl.) & +0.4 / +1.1 & +0.5 / 0.0 & +0.4 / +0.5 \\
\midrule
MOVE-only (post-lock) & 87.8 & 87.2 & 87.5 \\
\method + \fld{PLAN} (post-lock) & 90.45 & --- & --- \\
\bottomrule
\end{tabular}}
\caption{Stage-1 ablation and post-lock follow-ups. The final column averages seeds per initial state. S6 is pre-specified (95\% CI [+0.8, +2.5]). Factor rows are exploratory. The \fld{PLAN} row compares with seed 0 of \method (90.96\% before rounding).}
\label{tab:ablation}
\end{table}
\paragraph{Restoring \fld{PLAN}.}
With the same seed-0 recipe, prompt and premise rule, we prepended the plan to the training target, trained for two epochs and built a separate 73-demonstration pool. Over 3,330 matched states, 199 successes were unique to the restored plan and 216 to \method (3,012 versus 3,029 total). We retained all episodes, including four logged parse failures. We use 20,000 paired resamples within tasks and a two-sided exact McNemar test. The interval in Section~\ref{sec:context} concerns one seed and leaves small gains and losses plausible.

In a separate bf16 session we timed both policies on the same 59 first and 148 later decisions, rotating their order after three warm-up jobs. Each used its own greedy history and draft pool. Restoring the plan raised mean tokens before the first action token from 22.3 to 70.1 on later decisions, yet steady passes were 10.12 without and 10.11 with the plan. First decisions took 327.7 and 385.8\,ms, respectively, and later decisions took 191.1 and 190.1\,ms. Weighting as in App.~\ref{app:timing} gives 199.3 and 201.8\,ms per decision (ratio 1.013 [0.967, 1.062], 4,000 paired job resamples). The larger comparison in Table~\ref{tab:main} also changes other fields and the decoder.

\paragraph{Retained fields and a MOVE-only follow-up (post-lock).}
\method retains \fld{SUBTASK} and \fld{MOVE} for complementary roles---task-level context and the immediate motion command---and the premise rule is triggered by changes in \fld{SUBTASK}; we make no claim that this pair is minimal.
MOVE-only used Bare's training recipe without \fld{SUBTASK}. Each model used its own draft pool. On 3,330 matched states per seed, MOVE-only succeeded 2,924 and 2,903 times (seeds 0 and 1), versus 2,953 and 2,982 for Bare. The paired difference (MOVE-only minus Bare) averaged $-1.62$ percentage points (95\% CI $[-2.73, -0.56]$). At seed 0, MOVE-only used 8.8 steady passes versus 9.4 for Bare (Table~\ref{tab:allvariants}). Neither used the gripper prompt or premise, so this comparison leaves the role of \fld{SUBTASK} in triggering the premise untested.

\begin{table*}[t]
\centering\small
\setlength{\tabcolsep}{4.2pt}
\resizebox{\textwidth}{!}{%
\begin{tabular}{@{}llccrrrr@{}}
\toprule
& & & \multicolumn{2}{c}{Test success (3,330 ep.)} & \multicolumn{3}{c}{Cost per decision} \\
\cmidrule(lr){4-5}\cmidrule(lr){6-8}
Method & Decoder & Text & \% & vs.\ Coconut-14 [95\% CI] & Steady passes & ms (P0) & ms (A5) \\
\midrule
Coconut, 14 thoughts (streamlined) & latent & \xmark & 91.7 & --- & 21.0 & 349 & 436 \\
Coconut, $k{=}2$ (post-lock$^\ast$) & latent & \xmark & 92.7 & +1.0 [$-$0.1, +2.1] & 9.0 & 164 & 203 \\
Reasoning dropout + gripper prompt & greedy & \xmark & 90.7 & $-$1.1 [$-$2.3, +0.2] & 7.0 & 136 & 170 \\
\midrule
Full ECoT, released (no LoRA) & greedy & \cmark & dev 89.4$^\dagger$ & --- & 222.4 & 3,306 & 4,269 \\
Full ECoT, released (no LoRA) & SD & \cmark & dev 90.1$^\dagger$ & --- & 30.9 & 556 & 704 \\
Full ECoT + LoRA & greedy & \cmark & 90.8 & $-$1.0 [$-$2.2, +0.3] & 238.8 & n.t.$^\ddagger$ & 4,450 \\
\midrule
\method, seed 0 & SD, bf16 & \cmark & \textbf{91.0} & $-$0.8 [$-$2.0, +0.4] & 10.1 & 206 & 244 \\
\quad same checkpoint & greedy & \cmark & 91.2 & $-$0.5 [$-$1.7, +0.7] & 29.3 & 485 & 588 \\
\quad same checkpoint & SD, fp32 & \cmark & held-out 91.5$^\dagger$ & --- & 10.1 & 225 & 258 \\
\method, seed 1 & SD, bf16 & \cmark & 90.5 & $-$1.2 [$-$2.5, 0.0] & 10.1$^\S$ & n.t. & 249$^\S$ \\
Same input, mean of seeds 0/1 & SD, bf16 & \cmark & 90.3 & $-$1.4 [$-$2.5, $-$0.4] & 10.2$^\S$ & n.t. & 257$^\S$ \\
Bare, seed 0 & SD, bf16 & \cmark & 88.7 & $-$3.1 [$-$4.4, $-$1.8] & 9.4$^\S$ & n.t. & 232$^\S$ \\
MOVE-only, seed 0 (post-lock) & SD, bf16 & \cmark & 87.8 & $-$3.9 [$-$5.1, $-$2.2] & 8.8$^\S$ & n.t. & 217$^\S$ \\
\bottomrule
\end{tabular}}
\caption{Selected variants with P0 and A5 timing (the main-text Table~\ref{tab:main} uses A5 for matched arms). Test success (states 13--49) and per-decision cost. Steady passes are sequential forward calls per later decision; ms are episode-weighted means (decision 0 included; bf16, batch 1, 207 jobs) in two sessions that each timed the listed arms together: P0 on an idle host (median load 4.1) and the post-lock A5 session on a shared host (median load 36), where every arm ran 15--29\% slower; compare ms within a column only. n.t.: not timed in that session; we do not copy timing across checkpoints. $^\S$Decided on the arm's own greedy history with its own drafting pool (A5 only). $^\ast$Coconut $k{\in}\{0,2,4\}$ on the test states was run after the lock (exploratory). $^\dagger$No pre-specified test run; development (states 0--9) or held-out (10--12, $n{=}270$) success. $^\ddagger$Timed in an earlier controlled session (R3): 3,995\,ms vs.\ 233\,ms for \method. Dropout with SD on the same checkpoint: 6.6 passes, 137\,ms.}
\label{tab:allvariants}
\end{table*}

\begin{table}[htbp]
\centering\scriptsize
\setlength{\tabcolsep}{2.6pt}
\resizebox{\columnwidth}{!}{%
\begin{tabular}{@{}lcccc@{}}
\toprule
Method (decoder) & Dev 0--9 & Held-out 10--12 & Test 13--49 & All 50 \\
\midrule
\method (SD) & 91.9 & 87.0 & 91.0 & 90.9 \\
\method (greedy) & 90.4 & 91.9 & 91.2 & 91.1 \\
\method, seed 1 (SD) & 90.0 & 91.1 & 90.5 & 90.4 \\
Same input, seed 0 / 1 (SD) & --- & --- & 90.5 / 90.1 & --- \\
Gripper only, seed 0 / 1 (SD) & 89.2 / 90.0 & 91.9 / 90.7 & 89.8 / 89.5 & 89.8 / 89.7 \\
Bare, seed 0 / 1 (SD) & 88.7 / 90.0 & 87.4 / 89.3 & 88.7 / 89.5 & 88.6 / 89.6 \\
Full ECoT + LoRA (greedy) & 89.9 & 92.6 & 90.8 & 90.7 \\
Reasoning dropout + GRIPPER & 89.6 & 90.7 & 90.7 & 90.4 \\
Coconut-14 & 91.6$^a$ & 92.2$^a$ & 91.7 & 91.7 \\
\method (fp32, SD / greedy) & --- & 91.5 / 91.5 & --- & --- \\
\method, seed 1 (greedy) & 89.8 & 90.7 & --- & --- \\
\method, greedy on batch 2 & 91.1 & 92.6 & --- & --- \\
Gripper only (greedy), seed 0 / 1 & 90.2 / 88.7 & 88.5 / 90.0 & --- & --- \\
Bare (greedy), seed 0 / 1 & 88.0 / 90.7 & 87.4 / 88.1 & --- & --- \\
Full ECoT + LoRA + GRIPPER & 88.2 & 89.6 & --- & --- \\
Full ECoT, released & 89.4 & 87.0 & --- & --- \\
Full ECoT, released + SD & 90.1$^b$ & 89.6 & --- & --- \\
Fast-ECoT-style reuse & 90.3 & --- & --- & --- \\
No trace & 76.9 & 79.3 & --- & --- \\
\bottomrule
\end{tabular}}
\caption{Development and test runs (success, \%; 900, 270, 3,330 and 4,500 episodes). $^a$Release decoding path; the test uses the streamlined path. $^b$Earlier drafter on states 0--9, final drafter on 10--12.}
\label{tab:allruns}
\end{table}

\begin{figure*}[t]
  \centering
  \includegraphics[width=\textwidth]{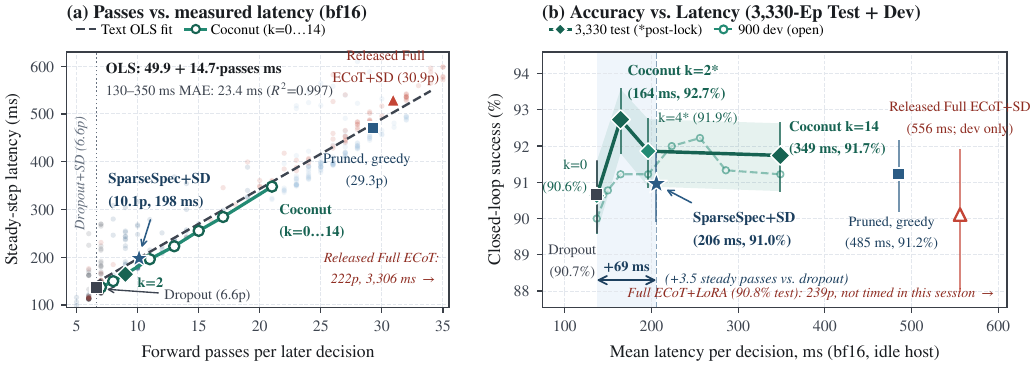}
  \caption{(a) Steady-step latency vs.\ sequential passes for all bf16 text jobs and Coconut $k{=}0\ldots14$ (idle-host session P0). (b) Success vs.\ latency: 3,330-episode test (filled, 95\% Wilson CIs; $\ast$post-lock) and 900-episode development sweep (open). Full ECoT + LoRA was not part of P0; its A5 time is in Table~\ref{tab:a5}.}
  \label{fig:cost}
\end{figure*}

% ==============================================================================
\section{Coconut with Fewer Thoughts}
\label{app:coconut}
\paragraph{The cost of an editable command.}
Of the 10.1 passes per decision after the first, 6.7 end on action tokens and 3.4 on text. Against Dropout with the same gripper prompt and speculative decoder, \method adds 3.5 such passes and 71\,ms per decision in A5 (95\% CI $[59,83]$\,ms).\footnote{The gap is 69\,ms in P0 (Figure~\ref{fig:cost}) and 74\,ms $[62,86]$ against greedy Dropout in A5 (Table~\ref{tab:a5}).}

Latent reasoning also incurs sequential cost. In a post-lock exploratory test, we truncate Coconut's 14 steps to 4, 2, or 0 without retraining (Table~\ref{tab:coconut}). Two steps cut passes from 21 to 9 at 92.7\% success ($+1.0$~pp $[-0.1,+2.1]$ vs.\ Coconut-14). Coconut-2 runs faster than \method in A5 and has higher observed success (Figure~\ref{fig:teaser}). Both explicit and latent policies can therefore use fewer sequential steps on these tasks.

Truncating Coconut's latent block at inference without retraining runs $k{+}7$ passes per decision.
On 360 recorded development decisions, truncation to $k{\le}10$ returned the release path's action on at most 36\% of decisions, yet closed-loop success stays flat across 900 development episodes and reaches 92.7\% at $k{=}2$ on the 3,330 test episodes (Table~\ref{tab:coconut}, post-lock exploratory).
Episode success measures whether the task is completed, not whether the policy behaves the same; the two can diverge substantially.

\begin{table}[htbp]
\centering\scriptsize
\setlength{\tabcolsep}{2.6pt}
\resizebox{\columnwidth}{!}{%
\begin{tabular}{@{}rrrrrrr@{}}
\toprule
$k$ & Passes & ms & Dev 900 & Test 3,330 & Test vs.\ $k{=}14$ [95\% CI] & $p$ \\
\midrule
0 & 7 & 137 & 90.0 & 90.6 & $-$1.1 [$-$2.2, 0.0] & 0.07 \\
1 & 8 & 150 & 90.8 & --- & --- & --- \\
2 & 9 & 164 & 91.2 & 92.7 & +1.0 [$-$0.1, +2.1] & 0.09 \\
4 & 11 & 196 & 91.2 & 91.9 & +0.1 [$-$1.0, +1.3] & 0.88 \\
6 & 13 & 223 & 92.0 & --- & --- & --- \\
8 & 15 & 256 & 92.2 & --- & --- & --- \\
10 & 17 & 286 & 91.3 & --- & --- & --- \\
14 & 21 & 349 & 91.2 & 91.7 & --- & --- \\
\multicolumn{2}{@{}l}{14, release (26 p.)} & 421 & 91.6 & --- & dev: +0.3 & 0.83 \\
\multicolumn{2}{@{}l}{\method + SD} & 206 & 91.9 & 91.0 & vs.\ $k{=}2$: $-$1.8 & 0.005 \\
\bottomrule
\end{tabular}}
\caption{Coconut truncated to $k$ thoughts at inference (no retraining; test $k{\in}\{0,2,4\}$ post-lock exploratory).}
\label{tab:coconut}
\end{table}

% ==============================================================================
\section{OOD and Zero-Shot Details}
\label{app:ood}

\begin{table}[htbp]
\centering\small
\setlength{\tabcolsep}{3.0pt}
\resizebox{\columnwidth}{!}{%
\begin{tabular}{@{}lccc@{}}
\toprule
& ID test & OOD $\pm$8\,cm & Goal, 0-shot \\
Method (no gripper prompt) & 3,330 & 270 / 90 & 100 / 50 \\
\midrule
Coconut ($k{=}14$) & 91.7 & 54.1 / 60.0 & 15.0 / 16.0 \\
Coconut ($k{=}2$, no retraining) & 92.7 & 53.0 / 53.3 & 15.0 / 16.0 \\
Reasoning dropout$^\S$ & 90.7 & 53.3 / 57.8 & --- \\
\method, Same input & 90.3 & 52.2 / 54.4 & 5.0 / 8.0 \\
Full ECoT, released & --- & \phantom{00.0}--- / 47.8 & \phantom{0}--- / \phantom{0}6.0 \\
\bottomrule
\end{tabular}}
\caption{Descriptive OOD results (\%). OOD: 270 paired episodes (3 per task) / the 90 first-trial episodes used for the full ECoT comparison. Goal: 100 episodes / the 50-episode subset (states 0--4) used for the full ECoT comparison. $^\S$Dropout uses the gripper prompt. Paired intervals in App.~\ref{app:ood}.}
\label{tab:ood}
\end{table}

Paired differences vs.\ Coconut-14 (95\% CI, McNemar $p$).
OOD $\pm$8\,cm ($n{=}270$): $k{=}2$ $-$1.1 [$-$6.3, +3.7] ($p{=}0.77$); dropout $-$0.7 [$-$6.3, +4.8] ($p{=}0.90$); Same input $-$1.9 [$-$7.4, +3.7] ($p{=}0.60$).

LIBERO-Goal ($n{=}100$): $k{=}2$ 0.0 [$-$3.0, +3.0] (post hoc $\pm$3\,pt TOST $p{=}0.02$); Same input $-$10.0 [$-$24.0, 0.0] ($p{=}0.006$); on the 50-episode subset, released full ECoT $-$10.0 [$-$28.0, 0.0] ($p{=}0.13$).
These comparisons had limited power for equivalence.

\paragraph{Object boxes under displacement.}
On 360 matched trials (including the original 90), released full ECoT succeeded 167 times with its own boxes, 174 with mirrored boxes and 176 with cross-task boxes. The paired differences were +1.94 [$-$3.06, +6.94] and +2.50 [$-$1.94, +6.94] points (20,000 task-cluster resamples). We retained 12 trials per intervention with no replacement. Neither swap established equivalence within $\pm3$ points (exploratory task-clustered Wald TOST, $p{=}0.344,0.414$).

% ==============================================================================
\section{Scripted Intervention Details}
\label{app:hitl}

All closed-loop interventions are scripted; no human participants were involved.

\paragraph{From describing to changing an action.}
\method's \textsc{Move} agrees with observed motion on 90.1\% of named axes. A rule reading decoded actions describes displacements over 10\,mm more accurately (micro-F1 87.5 vs.\ 77.1, Table~\ref{tab:steer}). Unlike a post-hoc description, \textsc{Move} is editable before action decoding.

We replace the first translational direction in an annotated command with its opposite (\emph{left} to \emph{right}) or a nondirectional word (\emph{lent}). Of the predictions initially unaligned with the target, 30.6\% switch to the target after reversal, versus 7.8\% for the control and 1.0\% after meaning-preserving paraphrases. Matching token counts leaves a 20.6~pp reversal--control gap. On each policy's own text, the gap is 20.8~pp $[17.8,23.9]$ for \method and 8.0~pp $[6.3,9.8]$ for released full ECoT. Of 2,050 annotated directions, 93.2\% match the net commanded motion over ten steps and 89.4\% match observed displacement. Direction words could therefore serve as action labels.

\paragraph{Additional closed-loop results.}
Repeating \emph{move left} can itself prevent a turn, which the sham controls for: at $H=3$, \method reverses direction in 22.5\% of sham runs and 30.7\% of natural runs. \method retains its advantage across snapshot sources and for reversals exceeding 5\,mm, and requiring an exact match to the first image shifts pooled effects by at most 0.6 points (Table~\ref{tab:a123}). In Table~\ref{tab:interfaces}A, the gripper prompt strengthens the full policy's release response and weakens the compact policy's, narrowing the compact advantage from 21.4 to 12.2 points (change $-9.2$ $[-17.2,-0.8]$). On the 192 snapshots where all four policies request the same axis and sign, the compact policy with the prompt retains a reversal advantage of 16.1 points $[9.5,23.1]$ over its full counterpart using sham and 8.3 points $[2.0,14.8]$ using natural execution. For Table~\ref{tab:interfaces}B, input edits reverse the source policy's direction whereas \fld{MOVE} edits reverse the evaluating policy's; matching on axis and sign alone, the \method gap is 3.5 points $[0.7,5.3]$ when all five interfaces agree ($n=903$) and 3.3 points $[0.5,5.1]$ when only the \method pair agrees ($n=1{,}128$, Table~\ref{tab:direction}).

Table~\ref{tab:steer} summarizes narration and selected edits. The closed-loop edit rows use the eligibility rules of Figure~\ref{fig:steer}.

\begin{table}[t]
\centering\small
\setlength{\tabcolsep}{2.6pt}
\resizebox{\columnwidth}{!}{%
\begin{tabular}{@{}lccc@{}}
\toprule
& Post-hoc & Full ECoT & \method \\
\midrule
\multicolumn{4}{@{}l}{\emph{Narration of executed motion (3,330 test episodes)}} \\
Added CPU time / steady calls & 0.09\,ms & 238.8$^\S$ & 10.1 \\
Direction sign precision & 95.7 & 90.6$^\S$ & 90.1 \\
Signed event micro-F1 ($>$10\,mm) & 87.5 & --- & 77.1 \\
Gripper-switch recall & 100.0 & 15.9$^\S$ & 16.2 \\
\midrule
\multicolumn{4}{@{}l}{\emph{Offline text edits (held-out frames)}} \\
Reversal (1,143 / 1,136) & \na & 13.9 & 30.6 \\
Non-direction control & \na & 3.4 & 7.8 \\
Two-way gripper ($n{=}243$) & \na & 19.8 & 33.7 \\
\midrule
\multicolumn{4}{@{}l}{\emph{Closed-loop edits, restored snapshots: edit $-$ sham (edit $-$ no edit), pt}$^\ddagger$} \\
Dir.\ reversal, $H{=}1$ & \na & +1.9 (+2.2) & +9.1 (+8.5) \\
Dir.\ reversal, $H{=}3$ & \na & +6.3 (+1.9) & +22.8 (+14.6) \\
Grasp release, $H{=}1$ & \na & +3.3 (+3.3) & +9.0 (+9.0) \\
Grasp release, $H{=}3$ & \na & +16.9 (+15.6) & +27.2 (+26.0) \\
Close on approach, $H{=}3$ & \na & $-$6.0 ($-$6.6) & $-$6.1 ($-$5.6) \\
\midrule
Supervised replay, net ($n{=}316$) & \na & --- & +1/316 \\
\bottomrule
\end{tabular}}
\caption{Narration vs.\ text edits (\%). Post-hoc: a rule-based verbalizer reading decoded action chunks; it has no upstream text to edit (\na: no such interface; not a measured zero). Full ECoT is the released checkpoint except $^\S$, which uses full ECoT + LoRA test episodes. Gripper-switch recall: share of decisions whose ten-step chunk contains any open or close transition (7,922 for \method) in which the text names the gripper; Appendix~\ref{app:followup} instead counts closure onsets (55.8\%). $^\ddagger$Schema-preserving edits, each policy on its own eligible snapshots ($n{=}$317--342 directional, 301--312 grasp, 333--360 approach; trials 0--1; both source policies pooled); CIs in Figure~\ref{fig:steer}.}
\label{tab:steer}
\end{table}

\paragraph{Motion words and controls.}
For narration, a hit requires a named axis, the correct sign and an observed displacement exceeding 10\,mm on that axis between decisions. On 51,818 paired decisions (92,756 events), \fld{MOVE} records 73,137 hits in 96,914 predictions. The rule reads the decoded chunk and records 82,231 in 95,125. Micro-F1 differs by 10.4 points [10.1, 10.7] in favour of the rule (2,000 paired episode resamples). Sign precision alone ignores magnitude.

In the post-lock offline comparison, we reverse the first non-rotational direction word or replace the same word with a non-direction word (e.g., \emph{left} to \emph{right} or \emph{lent}). We score the sign of the predicted command along that axis among predictions initially unaligned with the target. Of 1,400 frames per policy, 1,399 compact and 1,400 released traces had valid annotated baselines. Reversal denominators are 1,136 and 1,143, respectively. Meaning-preserving paraphrases flip toward the target on 1.0\% and 1.1\% of eligible frames (1,132 and 1,140). Restricting all three token sequences to equal length leaves reversal-minus-control gaps of 20.6 and 10.2 points (959 and 964 frames). Word frequency and fluency may still differ.

With greedy text and the same baseline filter, the paired gaps are 20.8 [17.8, 23.9] and 8.0 [6.3, 9.8] points (1,187 and 1,158 frames). Intervals use 10,000 demonstration resamples. Targets follow each policy's own text. With \fld{MOVE} fixed, substituting spatial terms in the generated rationale yields flips on 1.6\% and 13.8\% of 244 and 1,152 eligible frames. Eligibility depends on whether the policy writes a spatial term. Across 1,248 frames with a full ten-step window, 1,911 of 2,050 annotated axis mentions agree with the summed command sign (93.2\%) and 1,832 with observed displacement (89.4\%). These tests do not distinguish semantic inference from responding to an action label.

\paragraph{Earlier runs (superseded).}
Our earlier closed-loop runs (trial 0 of each task) decoded greedily until \fld{ACTION:}, replaced the whole span between \fld{MOVE:} and \fld{ACTION:}, rewound the KV cache to just after \fld{MOVE:}, fed the replacement and \fld{ACTION:}, and decoded the action greedily.
For full ECoT the span also contains \fld{GRIPPER POSITION: [x, y]}, which was therefore deleted on every grasp-release and forced-close decision and on held directional decisions 5 to $3{+}H$; only the first directional edit, which substituted a single word, kept it.
The two models were also run from their own trajectories, so grasp-release triggers fell on the same decision in only 44 of 79 shared tasks, directional denominators differed (83 vs.\ 75--76 tasks, and one full-ECoT task was eligible only in the $H{=}3$ run), and no no-edit baseline was recorded.
All earlier percentages reproduce from the raw records (e.g., 28/76 = 36.8\% directional reversal for full ECoT at $H{=}3$), but they are superseded by the matched design below.

\paragraph{Matched design for Figure~\ref{fig:steer}.}
The protocol, endpoints, eligibility rules and primary tests were frozen before any matched rollout; two amendments (restoration by replay; a sensitivity analysis on exactly restored rollouts) were recorded before outcome data were seen.
\emph{Snapshot bank}: \method and the released full ECoT each ran greedily from the initial states of trials 0 and 1 of all 90 tasks (seed 7, 10 settling steps, 10-step chunks), saving the full simulator state before decision 4 (directional), before decision 3 (approach-to-close) and before the first decision that commands closure with the fingers open ($>$50\,mm; grasp release).
\emph{Restoration}: setting the saved simulator state does not reproduce the camera image, because the renderer samples inside the control step; each snapshot is instead restored by creating a fresh environment, resetting it to the episode's initial state and replaying the recorded actions.
The first restored image is byte-identical to the original in 98.6\% of the 8,344 rollouts, and no-edit rollouts by the source policy reproduce its original trajectory in 98.2\%.
\emph{Arms}: every snapshot is continued by both policies under no edit; sham (rewind and re-feed the original \fld{MOVE} text and remainder); schema-preserving edit (rewind and feed the edited \fld{MOVE} text plus the original remainder, i.e.\ full ECoT keeps \fld{GRIPPER POSITION}); and, for full ECoT only, format-only (original \fld{MOVE}, remainder deleted) and the earlier field-deleting edit.
For \method the remainder is empty, so the last two arms coincide with sham and edit.
\emph{Edits}: directional---flip the first non-rotational direction word on the first decision, then feed ``move \textit{target}'' (sham: ``move \textit{source}''); grasp release---``open gripper''; approach-to-close---``close gripper'' (sham for both: the first decision's original \fld{MOVE} text).
\emph{Eligibility}: directional, the evaluating policy's own first \fld{MOVE} has a flippable word; grasp release, its no-edit first decision commands closure with open fingers; approach, the fingers are open ($>$55\,mm).
\emph{Endpoints}, read after $H$ decisions of the same rollout: signed displacement along the edited axis (reversal $>$0\,mm; strict $>$5\,mm); finger width $\ge$60\,mm (grasp release); a width reduction of $\ge$15\,mm (approach).
\emph{Statistics}: paired differences with 10,000-replicate task-clustered bootstrap CIs and exact McNemar tests; Holm correction over the four primary tests (edit $-$ sham at $H{=}3$: directional reversal and grasp release, for each policy).
Each edited decision logs the original text, the fed token ids, the cache crop position and the decoded action.

\paragraph{Results by subset.}
Table~\ref{tab:a123} splits the pooled results of Figure~\ref{fig:steer} and Table~\ref{tab:steer} into native snapshots (the evaluating policy produced the snapshot) and other-source snapshots (the other policy produced it).
Strict reversal ($>$5\,mm) and mean displacement give the same ordering.
Restricting to snapshot groups in which every arm's restored image matched exactly changes no pooled edit $-$ sham or edit $-$ no-edit effect by more than 0.6\,pt, and all four primary tests remain significant after Holm correction.
At $H{=}5$, 13--17 rollouts per policy ended (task success) before the fifth decision and were scored at their last state.

\begin{figure*}[t]
  \centering
  \includegraphics[width=0.8\textwidth]{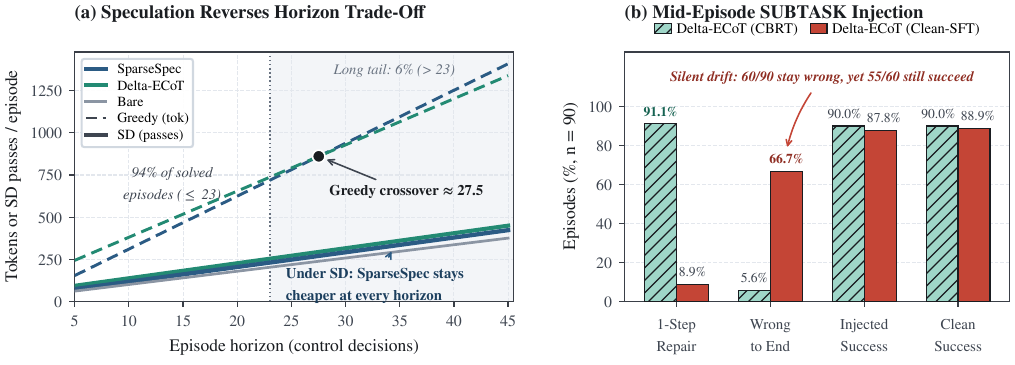}
  \caption{(a) Cost per episode vs.\ horizon for stateless and stateful variants (fitted lines; the greedy crossover lies beyond most observed episodes). (b) Belief persistence after a \fld{SUBTASK} injection.}
  \label{fig:stateful}
\end{figure*}

\paragraph{Matched training targets (post-lock).}
Table~\ref{tab:interfaces}A reuses the original \method rollouts. We compare Same input and \method with full-trace LoRA models without and with the gripper prompt, respectively. The 10,000-replicate cluster bootstrap resamples tasks. All four start from the same weights and use seed 0, two epochs, rank 32 and action weight 2.5. Both compact models use the premise rule. Each edit preserves subsequent fields, including full ECoT's gripper coordinates. The comparison uses 84 tasks for reversal and 79 for release. At $H{=}3$, the four sham-adjusted effects in the order full without prompt, full with prompt, compact without prompt and compact with prompt are 9.6, 9.9, 23.4 and 23.4 points for reversal, and 9.5, 14.9, 30.9 and 27.1 for release. Table~\ref{tab:interfaces} uses unrounded differences. At $H{=}3$, subtracting natural execution instead of sham gives compact-minus-full gaps of +9.2 and +7.9 points for reversal and +20.2 and +14.9 for release (without and with the prompt, respectively).

\paragraph{Five intervention interfaces (Table~\ref{tab:interfaces}B).}
For each of 90 LIBERO-90 tasks, \method and released full ECoT each supply eight trials. The five interfaces share 1,354 eligible reversal snapshots and 1,043 eligible grasp-release snapshots out of 1,440 candidates. At $H{=}3$, each effect subtracts the natural execution rate from the intervention rate on the same snapshots. Input edits replace the instruction with \emph{move [target]} or \emph{open the gripper}. Editing \fld{MOVE} preserves the instruction and subsequent fields. All interfaces request the same action for grasp release.

\begin{table}[!htbp]
\centering\small
\setlength{\tabcolsep}{2pt}
\begin{tabular*}{\columnwidth}{@{\extracolsep{\fill}}lrrr@{}}
\toprule
Subset & $N$ & $\Delta$ (pp) & 95\% CI \\
\midrule
All eligible & 1,354 & $+2.7$ & $[+0.4,+4.3]$ \\
All five agree & 903 & $+3.5$ & $[+0.7,+5.3]$ \\
\method pair agrees & 1,128 & $+3.3$ & $[+0.5,+5.1]$ \\
Remaining & 451 & $+1.1$ & $[-2.8,+5.0]$ \\
\bottomrule
\end{tabular*}
\caption{Target-matched directional intervention effects within \method (post-lock supplementary analysis). $\Delta$ is the \fld{MOVE} minus input difference in reversal gains over natural execution at $H{=}3$. Rows overlap. Remaining excludes the 903 five-way matches.}
\label{tab:direction}
\end{table}

\paragraph{Matching requested directions.}
Input edits reverse the source policy's direction and \fld{MOVE} edits reverse the evaluating policy's direction. Table~\ref{tab:direction} pairs the two gains on the same snapshots. The main estimate uses all eligible snapshots. For the post-lock supplementary analysis, we select by requested axis and sign alone, regardless of outcome.

The 903 five-way matches are among the 1,128 \method pairwise matches. Of the 451 without five-way agreement, the \method pair agrees on 225 and disagrees on 226. The interval for all 451 includes zero. Matched estimates apply only to the selected snapshots.

For Tables~\ref{tab:interfaces}B and~\ref{tab:direction}, we bootstrap tasks 20,000 times, keeping all eligible trials, sources and interfaces together by task. The paired 95\% intervals are unadjusted for multiplicity and separate from Figure~\ref{fig:steer}'s four Holm-adjusted tests.

\paragraph{Two-trial protocol and amendment.}
Figure~\ref{fig:steer} uses trials 0 and 1 (8,344 rollouts). Table~\ref{tab:interfaces}A and controls on this two-trial bank account for 13,275 additional post-lock rollouts, excluding Table~\ref{tab:interfaces}B. Prepending a command to the goal gave gains of 6.8, 2.3 and 5.1 points for reversal and 3.0, 1.9 and 0.7 for release (dropout, Coconut-2 and \method).

After interim results, Amendment S3-1 added instruction shams requesting the original direction or closure.

\begin{table}[t]
\centering\small
\setlength{\tabcolsep}{2.2pt}
\resizebox{\columnwidth}{!}{%
\begin{tabular}{@{}llcccc@{}}
\toprule
& & \multicolumn{2}{c}{Full ECoT} & \multicolumn{2}{c}{\method} \\
\cmidrule(lr){3-4}\cmidrule(lr){5-6}
Protocol & $H$ & native & other & native & other \\
\midrule
Dir.\ reversal & 1 & +3.2 [0.7, 6.3] & +1.2 [$-$1.9, 4.8] & +8.2 [3.5, 13.2] & +8.8 [4.7, 13.2] \\
Dir.\ reversal & 3 & +0.6 [$-$4.5, 5.8] & +3.1 [$-$1.2, 7.4] & +13.5 [7.3, 19.9] & +15.8 [9.9, 22.3] \\
Dir.\ reversal & 5 & +3.2 [$-$2.0, 8.3] & +6.7 [0.6, 13.3] & +11.7 [4.1, 19.2] & +9.9 [4.0, 16.4] \\
Grasp release & 1 & +2.6 [0.0, 6.0] & +4.1 [1.3, 7.4] & +11.1 [6.7, 16.1] & +6.7 [2.7, 11.2] \\
Grasp release & 3 & +17.6 [11.3, 24.7] & +13.5 [7.5, 20.1] & +27.8 [20.1, 36.0] & +24.0 [16.3, 32.2] \\
Close on approach & 3 & $-$7.2 [$-$12.7, $-$2.3] & $-$6.0 [$-$11.4, $-$0.6] & $-$6.1 [$-$10.6, $-$1.7] & $-$5.0 [$-$10.0, 0.0] \\
\midrule
\multicolumn{2}{@{}l}{$n$ (dir./grasp/approach)} & 154/153/167 & 163/148/166 & 171/162/180 & 171/150/180 \\
\bottomrule
\end{tabular}}
\caption{Matched closed-loop edits: edit $-$ no edit (pt, 95\% task-clustered bootstrap CIs) on native and other-source snapshots. Edit $-$ sham gives the same ordering (\texttt{A123\_RESULTS.md} in the reproducibility package).}
\label{tab:a123}
\end{table}

\paragraph{Controls for the earlier implementation (full ECoT, pooled).}
Format-only $-$ sham, which isolates deleting \fld{GRIPPER POSITION}: directional reversal $-$0.3 / +3.8 / +4.4\,pt at $H{=}1/3/5$; grasp release 0.0 / +3.0\,pt at $H{=}1/3$.
Old edit $-$ schema-preserving edit: directional $-$1.3 / $-$4.4 / $-$3.5\,pt; grasp release +4.3 / $-$2.3\,pt.
The schema change therefore had effects of a few points in both directions and does not account for the earlier gap between the models.

\paragraph{Other scripted runs.}
We greedily replayed all 316 failures of seed-1 speculative \method with and without a stall supervisor. After two consecutive displacements below 12\,mm, it cycles gripper, vertical and lateral commands. Of 112 unsuccessful unassisted replays it rescued 13, while 12 of 204 successes became failures. The net change was +0.32 points [$-$2.21, +2.94] (20,000 task-clustered resamples), conditional on selection by the original failures.

% ==============================================================================
\section{Post-Lock Follow-Up Analyses}
\label{app:followup}
All analyses in this section were run after the protocol lock and are exploratory. Unless stated otherwise, they reuse the snapshot banks, endpoints and task-clustered bootstrap (10,000 draws) described above. No earlier row was modified. Comparisons between different models are descriptive.

\paragraph{Rationale controls (Table~\ref{tab:rationale}).}
The four matched models of Table~\ref{tab:interfaces}A are evaluated on the same 303 reversal and 262 grasp snapshots at $H{=}3$. For each full-trace model, three arms are added. \emph{Rewrite}: the \fld{MOVE} edit, with the model's own rationale (\fld{MOVE REASONING}) rewritten by word substitution (source $\to$ target direction word; \emph{close} $\to$ \emph{open}, \emph{grasp} $\to$ \emph{release}). \emph{Delete}: the \fld{MOVE} edit, with the rationale removed. \emph{Delete-sham}: the rationale removed and \fld{MOVE} unchanged. Each arm rewinds the KV cache inside the model's own decoding of the edited decision.
Paired differences from the plain edit are, without and with the gripper prompt: rewrite $+8.6$ $[4.9,12.4]$ and $+4.6$ $[0.3,8.9]$~pp for reversal and $+1.5$ $[-2.3,5.8]$ and $-0.4$ $[-5.1,4.2]$~pp for release; delete $+8.9$ $[5.0,13.0]$ and $+6.6$ $[2.7,10.7]$~pp for reversal and $+26.0$ $[18.8,33.5]$ and $+15.6$ $[9.0,22.0]$~pp for release.
Deleting the rationale without an edit lowers sham reversal by 6.6 $[3.0,10.4]$ and 7.9 $[3.4,12.7]$~pp and leaves sham release almost unchanged (6.9 vs.\ 7.6\%, 6.5 vs.\ 5.7\%).
Word substitution may leave grasp-related content in the rationale, which could explain why rewriting does not help release. These arms cannot separate this from the effect of a shorter context.

\paragraph{Restatement.}
Restatement is read from the first decision of the sham arm, before any edit. A reversal snapshot counts if the rationale contains the source direction word, and a grasp snapshot if it contains \emph{close}, \emph{grasp}, \emph{grab} or \emph{grip}. Released full ECoT restates the command in 91.5\% of reversal and 74.0\% of grasp snapshots. \method writes a premise on 51 of 342 reversal and 265 of 323 grasp snapshots, and the premise mentions the edited word in 1.5\% and 6.2\% of all snapshots. The SparseSpec example in Section~\ref{sec:rq3} is the first clause of the full rationale \emph{``The cabinet is positioned to the left of the robot, so moving left and down will align it''}.

\paragraph{Second training seed.}
Table~\ref{tab:seed1} repeats the edits of Table~\ref{tab:interfaces}A with the seed-1 compact checkpoints (Appendix~\ref{app:variants}). One Same input reversal snapshot produced no valid rollout and is excluded.

\begin{table}[htbp]
\centering\small
\begin{tabular*}{\columnwidth}{@{\extracolsep{\fill}}lcc@{}}
\toprule
Policy, seed & Reversal & Release\\
\midrule
\method, 0 & 23.4 [17.7, 29.5] & 27.1 [20.3, 34.4]\\
\method, 1 & 21.5 [15.8, 27.5] & 27.1 [19.9, 34.7]\\
Same input, 0 & 23.4 [18.0, 29.1] & 30.9 [23.6, 38.7]\\
Same input, 1 & 23.2 [17.8, 28.7] & 33.6 [25.8, 41.5]\\
\bottomrule
\end{tabular*}
\caption{Edit $-$ sham (pp, $H{=}3$) for two training seeds on the snapshots of Table~\ref{tab:interfaces}A.}
\label{tab:seed1}
\end{table}

\paragraph{Command vocabulary (Table~\ref{tab:vocab}).}
Both variants retrain \method with the recipe of Appendix~\ref{app:impl} and seed 0, changing only the \fld{MOVE} text. A deterministic parser maps each command to a sequence of 18 primitives (six translations, eight rotations, \emph{slowly}, \emph{stop}, open and close gripper). Semantic symbols write each primitive as a fixed name (\texttt{<Y\_NEG>}, \texttt{<GRIP\_CLOSE>}). Arbitrary codes map the same primitives to \texttt{<C1>}--\texttt{<C18>} by a fixed random permutation. Closed-loop edits are written in each model's own vocabulary.
On the 3,330 test episodes, semantic symbols differ from words by $+0.36$~pp $[-0.78,+1.50]$ (208 vs.\ 196 discordant episodes, McNemar $p=0.58$) and arbitrary codes by $-1.29$~pp $[-2.58,0.00]$ (195 vs.\ 238, $p=0.043$). Closed-loop effects (edit $-$ sham, $H{=}3$) are 23.0 $[17.5,28.6]$ and 22.8 $[17.5,28.3]$~pp for reversal and 24.0 $[17.2,31.2]$ and 11.8 $[7.0,17.1]$~pp for release (words: Table~\ref{tab:seed1}, seed 0). Of the 303 reversal snapshots, 300 and 302 meet the eligibility rule for the two variants. Their latencies were logged in different sessions and are not compared.

\begin{table}[htbp]
\centering\small
\setlength{\tabcolsep}{2.5pt}
\begin{tabular*}{\columnwidth}{@{\extracolsep{\fill}}lcccc@{}}
\toprule
\textsc{Move} as & Success & Passes & Reversal & Release\\
\midrule
Words (\method) & 90.96 & 9.93 & 23.4 & \textbf{27.1}\\
Semantic symbols & 91.32 & 10.39 & 23.0 & 24.0\\
Arbitrary codes & 89.67$^{\ast}$ & 9.90 & 22.8 & 11.8\\
\bottomrule
\end{tabular*}
\caption{Command vocabulary (seed 0, post-lock). Success on 3,330 test episodes; passes per decision after the first, averaged over decisions in the test logs (not timing session A5); reversal and release as edit $-$ sham (pp, $H{=}3$) on the snapshots of Table~\ref{tab:interfaces}A. $^{\ast}$Paired difference from words $-1.29$~pp $[-2.58,0.00]$; semantic symbols $+0.36$~pp $[-0.78,+1.50]$.}
\label{tab:vocab}
\end{table}

\paragraph{Premise gate.}
Table~\ref{tab:gate} reports the premise interventions of Section~\ref{sec:context} on the 1,400 held-out probe frames, with ten-step gripper accuracy and demonstration-clustered intervals. Teacher-forced arms use the annotated \fld{SUBTASK} and \fld{MOVE}; free arms let the policy decode and only force the premise to be omitted or written. The always-premise policy is retrained with the recipe of Appendix~\ref{app:impl} and seed 0. On the 3,330 test episodes it differs from \method by $+0.15$~pp $[-1.05,+1.35]$ (201 vs.\ 196 discordant, $p=0.84$) and needs 11.90 instead of 9.93 passes per decision after the first, averaged over decisions as in Table~\ref{tab:main}. Averaging per-episode means that include the first decision gives 12.64 and 10.87. Passes here come from the test logs; Table~\ref{tab:main} takes them from timing session A5 (10.1), so the two sources are not compared.

\begin{table}[htbp]
\centering\footnotesize
\setlength{\tabcolsep}{2pt}
\begin{tabular*}{\columnwidth}{@{\extracolsep{\fill}}lcc@{}}
\toprule
Contrast & All frames & Near switches\\
\midrule
Forced, delete & $-0.85$ $[-1.5,-0.3]$ & $-1.68$ $[-3.3,-0.4]$\\
Forced, add & $+0.36$ $[0.0,+0.8]$ & $+2.17$ $[0.0,+6.5]$\\
Free, delete & $-1.41$ $[-2.4,-0.5]$ & $\mathbf{-3.86}$ $[-6.9,-1.1]$\\
Free, add & $+0.43$ $[-0.1,+0.9]$ & $+0.81$ $[-2.0,+3.4]$\\
\bottomrule
\end{tabular*}
\caption{Premise interventions (change in ten-step gripper accuracy, pp). Forced: teacher-forced \fld{SUBTASK} and \fld{MOVE}. Delete removes a premise where the policy (free) or the training rule (forced) writes one; add forces one elsewhere. Frames: 545--855 (all) and 46--197 (near switches) per contrast.}
\label{tab:gate}
\end{table}

\paragraph{Reading the command before it acts.}
On the 3,330 test episodes of \method (55,158 decisions, 4,197 closure onsets), a monitor that fires when \fld{MOVE} says \emph{close gripper} detects 55.8\% $[51.7,59.8]$ of onsets at the onset decision and 0.3\% one decision earlier, with 72.1\% precision and false alarms on 1.8\% of other decisions. Adding \fld{SUBTASK} changes raises recall to 82.2\% at a false-alarm rate of 17.9\%. Because \fld{MOVE} is decoded before the action, the command can still be edited when the monitor fires. On the grasp snapshots of Figure~\ref{fig:steer} where the policy's own \fld{MOVE} said \emph{close gripper}, the edit raises release by 29.3~pp $[22.2,36.8]$ over sham for \method ($n=215$) and by 18.4~pp $[12.6,25.0]$ for released full ECoT ($n=207$) at $H{=}3$.

\section{Stateful Belief Analysis}
\label{app:stateful}

Instead of rewriting \fld{SUBTASK} at every decision, one can keep a textual belief $B_{t-1}$ in the prompt and decode incremental edits (\fld{DIFF:}/\fld{KEEP:}) after decision 0.
We trained DELTA-ECoT with the same prompt, premise and LoRA recipe under two curricula: clean previous beliefs (CLEAN-SFT: 85\% $B^\ast_{t-10}$, 15\% none) and corruption-based recovery training (CBRT: 45\% clean, 20\% stale $t{-}20/30$, 20\% \fld{SUBTASK}/\fld{MOVE} corrupted, 15\% none).
Under greedy decoding DELTA-ECoT's later edits are shorter (24.9 vs.\ 30.2 tokens) but its first decision is longer (173.6 vs.\ 46.1 tokens); fitted linear token-cost models cross at $\sim$27.5 decisions, beyond the $\le$23 decisions of 94\% of solved episodes, so the crossover is an extrapolation outside most of the observed range.
Under speculation \method has a lower intercept (38.5 vs.\ 57.7 passes) and a similar slope (8.74 vs.\ 8.91; Figure~\ref{fig:stateful}a); both reach 90.8\% over 1,170 episodes.
Injecting a wrong \fld{SUBTASK} into $B_{t-1}$ before decision 5 in 90 paired tasks (Table~\ref{tab:stateful}): CLEAN-SFT repairs it at the next step in 8/90 episodes and keeps it to the end in 60/90, yet 55 of those 60 succeed.
CBRT raises next-step repair to 91.1\% for these in-distribution corruptions.
Successful episodes with a wrong stored belief show that the stored text and the behaviour can diverge; they do not identify what the policy relies on instead (e.g.\ vision, action history, or the unaffected \fld{MOVE} text).

\begin{table}[htbp]
\centering\scriptsize
\setlength{\tabcolsep}{2.5pt}
\resizebox{\columnwidth}{!}{%
\begin{tabular}{@{}lcccc@{}}
\toprule
Stateful policy ($n{=}90$) & 1-step repair & Wrong to end & Still succeed & Clean succ. \\
\midrule
DELTA-ECoT (CLEAN-SFT) & 8.9\% (8) & 66.7\% (60) & 91.7\% (55/60) & 88.9\% \\
DELTA-ECoT (CBRT) & 91.1\% (82) & 5.6\% (5) & --- & 90.0\% \\
\bottomrule
\end{tabular}}
\caption{Belief persistence under a \fld{SUBTASK} injection before decision 5.}
\label{tab:stateful}
\end{table}

% ==============================================================================
\section{External Baselines}
\label{app:external}

We evaluated three released external policies on the same 3,330 locked test episodes, with their official checkpoints and settings and without fine-tuning (Table~\ref{tab:external}).
Object-list R\&B-EnCoRe (LIBERO-90) and InSpireVLA (LIBERO-90 with additional visual question answering) achieved 2,829 and 2,960 successes using RGB and instructions with eight- and seven-step chunks, respectively. MINT-4B adds wrist images and eight-dimensional proprioception and executes four steps per 16-step chunk. It achieved 3,217 successes compared with 3,029 for \method. These comparisons mix training, action horizons and inputs.

\begin{table}[htbp]
\centering\small
\setlength{\tabcolsep}{3pt}
\begin{tabular*}{\columnwidth}{@{\extracolsep{\fill}}lrr@{}}
\toprule
Policy & Success [95\% CI] & ms \\
\midrule
R\&B-EnCoRe & 85.0 [83.7, 86.1] & 1,687 \\
InSpireVLA & 88.9 [87.8, 89.9] & 207 \\
MINT-4B & 96.6 [95.9, 97.2] & 151 \\
\method & 91.0 [89.9, 91.9] & 233 \\
\bottomrule
\end{tabular*}
\caption{Locked test states (Wilson intervals). R\&B and \method share R3. InSpireVLA and MINT (fp32) have separate timing sessions.}
\label{tab:external}
\end{table}

\paragraph{Paired outcomes.}
Against R\&B-EnCoRe \citep{ganai2026rnb}, \method alone succeeds on 406 initial states and R\&B alone on 206. For InSpireVLA \citep{zhang2026inspire} the counts are 312 and 243. These pairs yield the differences in Table~\ref{tab:main}. Against MINT-4B \citep{huang2026mint}, trained on 130 LIBERO tasks, the counts are 96 and 284 ($-$5.6 points [$-$6.7, $-$4.6]). The strongest observed success rate belongs to MINT, with a larger backbone and richer inputs.

% Three linked tables are kept together after the original numbered tables.
\clearpage
\begin{table*}[p]
\centering
\normalsize
\setlength{\tabcolsep}{3pt}
\begin{tabular*}{\textwidth}{@{\extracolsep{\fill}}cllcrrrr@{}}
\toprule
ID & LoRA target & Decoder & Gripper & Successes & Success (\%) & Mean calls & ms/decision \\
\midrule
A & Full ECoT & Greedy & No & 3,023 & 90.78 & 238.1 & 4,172.6 \\
B & Full ECoT & SD     & No & 3,030 & 90.99 & 44.7  & \textbf{739.7} \\
E & Compact & Greedy & No & 3,036 & 91.17 & 34.7 & 588.1 \\
F & Compact & SD & No & 3,015 & 90.54 & 12.9 & \textbf{236.7} \\
\midrule
G & Full ECoT & Greedy & Yes & --- & --- & 233.3 & 4,129.4 \\
H & Full ECoT & SD & Yes & --- & --- & 44.2 & 734.8 \\
C & Compact & Greedy & Yes & 3,038 & 91.23 & 33.6 & 558.6 \\
D & Compact & SD & Yes & 3,029 & 90.96 & 12.4 & 232.0 \\
\bottomrule
\end{tabular*}
\caption{Matched timing and closed-loop evaluation (post-lock follow-up, training seed 0). All arms receive RGB and instructions. The gripper column indicates an additional prompt. Mean calls average all 207 decisions, including the first, whereas latency weights first and later decisions by episode frequency. Success uses 3,330 paired episodes per evaluated arm. G and H were timed only.}
\label{tab:conditions}

\bigskip
\begin{tabular*}{\textwidth}{@{\extracolsep{\fill}}llcrr@{}}
\toprule
Comparison & Condition & Ratio & Speedup & 95\% CI \\
\midrule
Full vs.\ compact, same inputs & Greedy & A/E & 7.09$\times$ & [6.04, 8.10] \\
\textbf{Full vs.\ compact, same inputs} & \textbf{SD} & \textbf{B/F} & \textbf{3.12$\times$} & \textbf{[2.73, 3.48]} \\
Full vs.\ compact, both with gripper & Greedy & G/C & 7.39$\times$ & [6.26, 8.42] \\
Full vs.\ compact, both with gripper & SD & H/D & 3.17$\times$ & [2.74, 3.56] \\
\midrule
Greedy vs.\ SD & Full, no gripper & A/B & 5.64$\times$ & [5.31, 5.95] \\
Greedy vs.\ SD & Compact, no gripper & E/F & 2.48$\times$ & [2.35, 2.64] \\
Greedy vs.\ SD & Compact, with gripper & C/D & 2.41$\times$ & [2.30, 2.53] \\
\midrule
Full vs.\ deployed policy & Greedy & A/C & 7.47$\times$ & [6.33, 8.52] \\
Full vs.\ deployed policy & SD & B/D & 3.19$\times$ & [2.76, 3.58] \\
Overall system & Greedy vs.\ SD & A/D & 17.98$\times$ & [15.02, 20.64] \\
\bottomrule
\end{tabular*}
\caption{Latency ratios in the post-lock follow-up. Each ratio divides the first arm's latency by the second's. B/F is the primary comparison. Both sides of G/C and H/D use A's first-decision weight, so those ratios cannot be read off the rounded arm means. Intervals use 20,000 paired task bootstrap draws across 30 tasks.}
\label{tab:ratios}

\bigskip
\begin{tabular*}{\textwidth}{@{\extracolsep{\fill}}lrrrrrr@{}}
\toprule
Contrast & Left only & Right only & Difference (pp) & 95\% CI (pp) & McNemar $p$ & TOST $p$ \\
\midrule
B$-$A & 186 & 179 & $+0.210$ & $[-0.871,+1.291]$ & 0.7535 & 0.0008644 \\
F$-$E & 150 & 171 & $-0.631$ & $[-1.682,+0.390]$ & 0.2643 & 0.005836 \\
D$-$C & 161 & 170 & $-0.270$ & $[-1.261,+0.751]$ & 0.6602 & 0.0006582 \\
F$-$B & 205 & 220 & $-0.450$ & $[-1.772,+0.751]$ & 0.4971 & 0.009451 \\
E$-$A & 225 & 212 & $+0.390$ & $[-1.141,+1.802]$ & 0.5660 & 0.01746 \\
\bottomrule
\end{tabular*}
\caption{Paired closed-loop success differences in the post-lock follow-up (left minus right). Counts identify episodes in which only one policy succeeded. Intervals resample 90 tasks. Exact McNemar tests use episode pairs. All five contrasts meet the task-level two one-sided tests (TOST) criterion for equivalence within $\pm2$ percentage points. Tests are unadjusted.}
\label{tab:paired}
\end{table*}

\end{document}